\documentclass[10pt,letterpaper,logo,twocolumn]{templates/style}

\usepackage{mathtools}
\usepackage{multirow}
\usepackage{templates/algorithm}
\usepackage{templates/algorithmic}
\usepackage{xurl}

\newtheorem{proposition}[theorem]{Proposition}
\newcommand{\methodname}{Depth-MOPD}

\usepackage{fontawesome5}

\title{%
  \texorpdfstring{\raisebox{-0.35em}[0pt][0pt]{\includegraphics[height=1.4em]{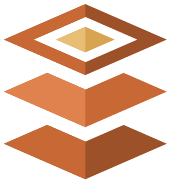}}\hspace{0.24em}}{}%
  A Fusion of Minds: Multi-Teacher On-Policy Distillation across Dynamic Depth}
\runningtitle{A Fusion of Minds: Multi-Teacher Distillation across Depth}

\newcommand{\paperauthors}{Runyang~You, Zhiyuan~Liu, Juntao~Cheng, Tiezheng~Yu, Yongqi~Li, Wenjie~Li}
\makeatletter
\renewcommand{\AB@authnote}[1]{}
\hypersetup{pdftitle={\@title},pdfauthor={\paperauthors}}
\makeatother
\DeclareRobustCommand{\Institution}[4][1.36em]{%
  \mbox{\textsuperscript{#2}\hspace{0.15em}%
    \raisebox{\dimexpr0.325em-0.5\height\relax}{\includegraphics[height=#1]{figures/affiliations/#3.png}}%
    \hspace{0.25em}#4}%
}
\author{%
  Runyang~You\textsuperscript{1,4},
  Zhiyuan~Liu\textsuperscript{2},
  Juntao~Cheng\textsuperscript{3},
  Tiezheng~Yu\textsuperscript{4},
  Yongqi~Li\textsuperscript{1}\advisor,
  Wenjie~Li\textsuperscript{1}\\
  \Affilfont
  \Institution{1}{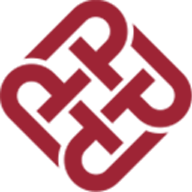}{The Hong Kong Polytechnic University}\qquad
  \Institution{2}{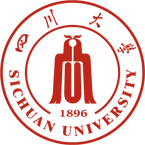}{Sichuan University}\\
  \Institution{3}{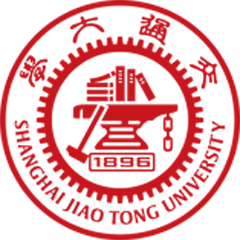}{Shanghai Jiao Tong University}\qquad
  \Institution[1.10em]{4}{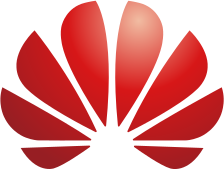}{Huawei Technologies Ltd.}\\
  \Affilfont\texttt{runyang.y@outlook.com, liyongqi0@gmail.com}%
}

\begin{document}
\raggedbottom

\begin{abstract}
  Multi-teacher on-policy distillation (MOPD) consolidates reinforcement learning (RL) specialists into a single student, yet mainstream methods supervise only the final output, overlooking how predictions take shape across depth.
  We find that RL specialists diverge most from their shared base model at intermediate layers, where large teacher--student gaps persist under output-only distillation.
  We propose \methodname{} to realize a \emph{fusion of minds} across depth: along student trajectories, it fuses specialists' intermediate predictions weighted by alignment with the student's needs and uses the resulting losses to dynamically select high-loss layers online.
  Across two model families and three scales in mathematics, coding, and instruction following, \methodname{} closes roughly 90\% of the base-to-specialist gap, outperforms all output-only baselines (8.2--14.5 percentage points higher overall recovery than domain-routed MOPD), and surpasses the coding specialist on average at every scale.
  Dynamic layer selection further outperforms full-depth supervision with 39.7\% less training compute.
  Analysis shows that intermediate layers sustain broader specialist fusion than final outputs, shifting from balanced early mixtures to domain-specific deeper ones.
\end{abstract}

\newcommand{\TitleLinks}{%
  \centering
  \vspace{6pt}%
  {\noindent\absfont\fontsize{11}{13}\selectfont
    \faGithub\ Project Page: \url{https://github.com/ModalityDance/Depth-MOPD}\par}%
}

\begin{teaserfigure}
  \includegraphics[width=\textwidth]{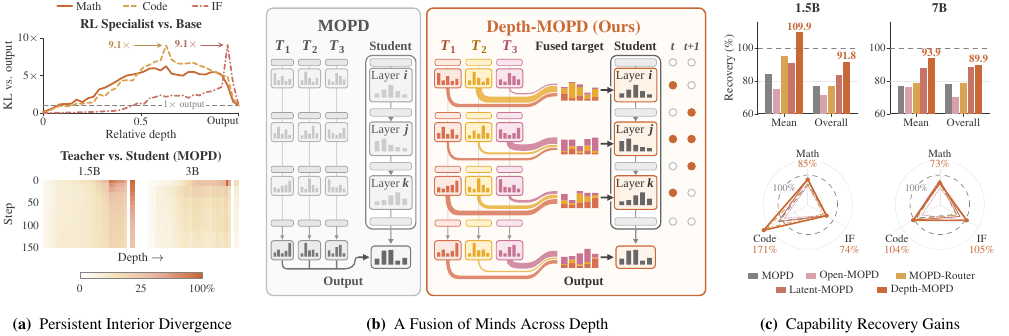}
  \caption{\textbf{Multi-teacher on-policy distillation across depth.}
    (a) Top: depthwise RL specialist--base KL relative to output KL on SmolLM3-3B.
    Bottom: teacher--student KL trajectories during output-only MOPD on R1-Distill-Qwen-1.5B and SmolLM3-3B (relative to each trace's initial peak on a square-root scale; detached columns show output KL).
    (b) \methodname{} fuses intermediate teacher predictions at dynamically selected depths.
    Ribbon widths show each teacher's mean weight over active tokens in one example.
    (c) Capability recovery on DeepSeek-R1-Distill-Qwen-1.5B and 7B.}
  \label{fig:overview}
\end{teaserfigure}

\setlength{\TitleTopSkip}{5pt}
\setlength{\TitleFigureSep}{4pt}
\setlength{\TitleBodySep}{2pt}
\maketitle
\clearpage

\section{Introduction}

Reinforcement learning (RL) has emerged as an important approach to improving the capabilities of large language models (LLMs)~\citep{schulman2017ppo,ouyang2022instructgpt,shao2024deepseekmath}.
While domain-specialized RL models excel individually at tasks such as mathematical reasoning and coding~\citep{ma2026mopd},
practical deployment often demands a single model that unifies these complementary strengths.
Multi-teacher on-policy distillation (MOPD) integrates independently trained domain experts into a single student, an approach used in post-training DeepSeek-V4~\citep{deepseek2026v4}, Kimi K3~\citep{kimi2026k3}, and MiMo-V2-Flash~\citep{xiaomi2026mimov2flash}.
During distillation, teachers provide dense token-level supervision on student-generated responses,
guiding the student to align its next-token predictions with those of the teachers at the final output layer~\citep{gao2026open-mopd,xu2026mopd-router}.

These final output distributions are only the surface manifestation of a specialist's expertise.
Reasoning behaviors elicited by RL, such as reflection and self-correction~\citep{guo2025deepseekr1}, reflect changes in which continuations the model favors during generation.
At each generation step, these preferences take shape progressively as successive transformer layers refine the model's next-token prediction~\citep{geva2022transformer,belrose2023eliciting,du2026fixedsae,gupta2026manybiases}.
Mainstream MOPD methods, however, apply supervision exclusively at the final output layer, leaving these intermediate layers without direct guidance~\citep{ma2026mopd,gao2026open-mopd,xu2026mopd-router,sun2026d3-mopd,yin2026h-opd}.
Since the student is initialized from the specialists' shared base model, the prediction shifts induced by RL define the initial gaps that distillation seeks to close.
To see where intermediate supervision might improve upon output matching alone, we ask two questions.
Where along the network depth does RL most strongly alter next-token predictions?
To what extent does output-only MOPD close these gaps as training progresses?

We use each model's language-modeling head to read out next-token predictions at every layer.
Figure~\ref{fig:overview}(a) reveals two patterns.
(1) \emph{Across depth}, specialist--base divergence peaks in the middle-to-late layers and drops sharply at the output.
On SmolLM3-3B, the peak divergence is roughly nine times the output divergence for both coding and instruction following.
(2) \emph{Over training}, output-only MOPD rapidly narrows the teacher--student gap at the final layer, while substantial gaps persist at intermediate layers.
Moreover, these gaps concentrate at different depths across backbones and domains and narrow at different rates during training (\S\ref{subsec:prelim-observations}).

We propose \methodname{} to realize a \emph{fusion of minds} across network depth, as illustrated in Figure~\ref{fig:overview}(b).
Since specialists diverge most from their shared base at intermediate depths, we extend output-level MOPD to a set of intermediate layers.
At each selected depth, we use the models' native language-modeling heads to read out next-token predictions from the student and all specialists along the student's own trajectories.
To allow complementary specialists to jointly shape the student's predictions as they evolve across depth, we fuse their intermediate log-probabilities into a single supervision target at each selected layer and token.
Each specialist contributes in proportion to how well its proposed update aligns with the predictive shift it acquired through RL relative to the shared base model~\citep{xu2026mopd-router}.
The loss against this fused target also indicates where the student still needs guidance.
At each update, \methodname{} prioritizes layers with high recent losses and reserves one slot for the least-visited layer, adapting its selection without extra diagnostic passes.

We evaluate how well \methodname{} integrates three specialists in mathematics, coding, and instruction following across two model families and three scales.
At every scale, \methodname{} closes approximately 90\% of the overall performance gap between the base model and the specialists.
It consistently outperforms all output-only MOPD baselines, improving overall capability recovery by 8.2 to 14.5 percentage points over domain-routed MOPD.
On both backbones shown in Figure~\ref{fig:overview}(c), \methodname{} ranks first in overall score and both recovery metrics among all methods evaluated, including intermediate hidden-state distillation.
Notably, the unified student surpasses the coding specialist in average coding performance at all three scales.
In a controlled ablation, dynamic depth selection improves overall recovery by 4.60 percentage points over full-depth supervision while reducing training compute by 39.7\%.
A closer look at the fusion weights reveals that intermediate predictions draw on a broader mixture of specialists than final outputs do, with balanced contributions in early layers giving way to domain-specific mixtures in deeper layers.

Our contributions are as follows:
\begin{itemize}[leftmargin=*,noitemsep,topsep=2pt]
    \item We show that RL-induced expertise manifests primarily in intermediate predictions and that under output-only MOPD, teacher--student discrepancies persist at different depths across backbones and domains.

    \item We propose \methodname{}, which aligns intermediate next-token predictions via native heads, fuses specialists by base-relative alignment, and dynamically selects high-discrepancy depths online.

    \item Across two families and three scales, \methodname{} consistently outperforms output-only MOPD baselines, surpasses full-depth supervision at 39.7\% lower compute, and sustains genuine depthwise multi-expert fusion.
\end{itemize}

\section{Preliminaries and Motivating Observations}
\label{sec:preliminary}

We first formalize typical multi-teacher on-policy distillation (\S\ref{subsec:prelim-mopd}), and then probe how teacher--student alignment behaves inside the network during training (\S\ref{subsec:prelim-observations}).

\subsection{Multi-Teacher On-Policy Distillation}
\label{subsec:prelim-mopd}

Given $M$ domain-specialist teachers $\{T_m\}_{m=1}^M$ developed from a shared base model $B$, multi-teacher on-policy distillation (MOPD) consolidates their capabilities into a single student $S$ by training on the student's own responses~\citep{ma2026mopd,gao2026open-mopd}.
As the student generates a trajectory, the specialists evaluate the same prefixes to provide dense next-token supervision, either by assigning each prompt to its domain-matched teacher~\citep{ma2026mopd} or by combining token-level teacher signals relative to $B$~\citep{xu2026mopd-router}.

Formally, given a prompt $x \sim \mathcal{D}$ and an on-policy student response $y \sim \pi_\theta^S(\cdot \mid x)$, let $p_{S,t}$ and $\hat{p}_{T,t}$ denote the student's output distribution and the teacher target over vocabulary $\mathcal{V}$ at token position $t$ with prefix $(x, y_{<t})$.
In the reverse-KL formulation, output-level distillation minimizes
\begin{equation}
  \mathcal{L}_{\mathrm{OPD}}(\theta)
  = \mathbb{E}_{x,y}\!\left[
    \frac{1}{|y|} \sum_{t=1}^{|y|}
    D_{\mathrm{KL}}\!\left(p_{S,t} \,\|\, \hat{p}_{T,t}\right)
  \right].
  \label{eq:prelim-opd}
\end{equation}
In practice, the divergence over $\mathcal{V}$ is evaluated on the student's top-$K$ candidate tokens at each position, with the teacher--student log-probability difference serving as the token-level supervision signal.
Mainstream MOPD methods apply this objective only at the final output layer, leaving intermediate layers without direct supervision as next-token predictions are formed.

\subsection{A Preliminary Study}
\label{subsec:prelim-observations}

\begin{figure}[t]
  \centering
  \includegraphics[width=\columnwidth]{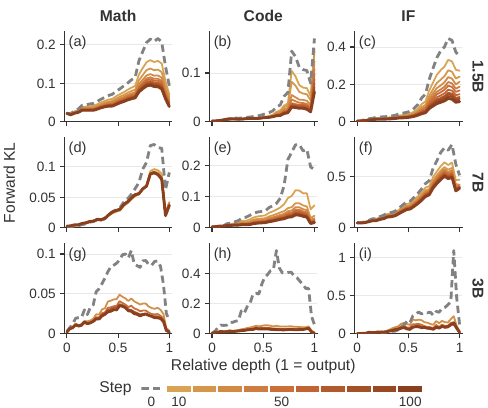}
  \caption{\textbf{Intermediate teacher--student divergence persists and peaks at different depths across backbones and domains.}
    Full-vocabulary forward KL $D_{\mathrm{KL}}(p_{T_m}^{(\ell)} \,\|\, p_S^{(\ell)})$ in nats during domain-routed MOPD across Math, Code, and IF for R1-Distill-Qwen-1.5B, R1-Distill-Qwen-7B, and SmolLM3-3B (top to bottom).
    Dashed gray marks initialization; orange curves progress from light to dark over training steps.
    Depth is normalized from 0 at the first block to 1 at the output.}
  \label{fig:depth-profiles}
\end{figure}

To see how output-only supervision affects internal predictions, we read out the layer-$\ell$ next-token distributions $p_{S,t}^{(\ell)}$, $p_{B,t}^{(\ell)}$, and $p_{T_m,t}^{(\ell)}$ across the $L$ blocks using each model's native final normalization and unembedding head~\citep{geva2022transformer,belrose2023eliciting}.
Figure~\ref{fig:depth-profiles} plots the token-averaged forward KL $D_{\mathrm{KL}}\big(p_{T_m,t}^{(\ell)} \,\|\, p_{S,t}^{(\ell)}\big)$ across all three domains during domain-routed MOPD on R1-Distill-Qwen-1.5B/7B and SmolLM3-3B, while Figure~\ref{fig:overview}(a) summarizes the specialist--base KL ratio on SmolLM3-3B (top) and the step-by-depth teacher--student KL heatmaps on R1-Distill-Qwen-1.5B and SmolLM3-3B (bottom).

\paragraph{Observation 1: Specialist expertise manifests primarily in intermediate predictions.}
Comparing each specialist with the base model $B$ shows that their divergence is strongly non-monotonic across depth: it stays small in early blocks, surges to a pronounced peak in middle-to-late layers, and typically drops substantially by the final output (top of Figure~\ref{fig:overview}(a) and step~0 in Figure~\ref{fig:depth-profiles}).
In the 1.5B and 7B models, interior divergence reaches up to $2.3\times$ the output-layer KL. In the 3B model, interior peaks range from $6.3\times$ to $9.1\times$ the output-layer KL across domains.
Final output distributions of each specialist therefore capture only part of the expertise induced by RL, while the largest departures from the base emerge inside the network.

\paragraph{Observation 2: Intermediate divergence persists at different depths across backbones and domains.}
As domain-routed MOPD progresses (orange curves in Figure~\ref{fig:depth-profiles}), output-layer divergence drops rapidly, yet substantial discrepancies persist inside the network.
These discrepancies concentrate in deeper blocks on the 1.5B and 7B models, whereas on the 3B model they span a broad band of middle layers in mathematics and coding.
The gaps can narrow at very different rates even when the peak depth within each domain remains stable.
For example, from step~10 to step~100 on the 7B model, intermediate KL consistently peaks at block~23 in coding and block~24 in mathematics.
Over this interval, peak KL falls from 0.120 to 0.041 nats in coding but changes little in mathematics (0.096 to 0.090 nats).

These findings motivate extending multi-teacher distillation into intermediate layers and using the student's current prediction gaps to guide the allocation of supervision.

\section{Methodology}
\label{sec:method}

To achieve a \emph{fusion of minds} inside the student, \methodname{} brings multi-teacher on-policy distillation across network depth, fusing specialists' internal predictions rather than matching only final outputs or routing each token to teachers.
Realizing this idea requires answering three design questions:
\emph{how to distill} intermediate predictions along the student's trajectories (\S\ref{subsec:overall-objective}),
\emph{how to fuse} multiple specialists into a depth-specific target (\S\ref{subsec:ler}),
and \emph{which depths} to supervise as training progresses (\S\ref{subsec:dsp}).

\begin{figure*}[t]
  \centering
  \includegraphics[width=\textwidth]{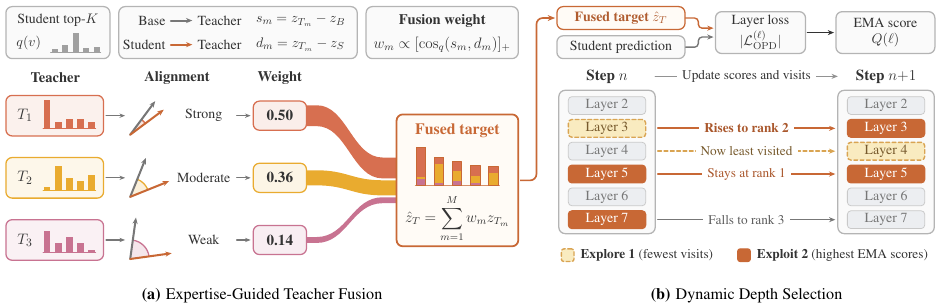}
  \caption{\textbf{Expertise-guided teacher fusion and dynamic depth selection in \methodname{}.}
    (a) On the student's top-$K$ candidates, we compare each teacher's shift from the shared base (gray) with its proposed update to the student (orange).
    In this example, a smaller angle under the $q$-weighted centered cosine yields a larger fusion weight, shown by a wider ribbon.
    (b) Each selected layer's loss against the fused target updates its exponential moving average (EMA) score.
    Here, layer~3 rises to second place after exploration and replaces layer~7 at step~$n{+}1$, while layer~4 takes the exploration slot.}
  \label{fig:method}
\end{figure*}

\subsection{On-Policy Distillation of Intermediate Predictions}
\label{subsec:overall-objective}

We apply on-policy distillation to next-token predictions read out at selected intermediate depths, using each model's native final normalization and vocabulary head (\S\ref{subsec:prelim-observations}) without any trainable projection heads.
As in output-level MOPD, supervision at block $\ell$ is evaluated on the student's own top-$K$ candidates $\mathcal{K}_t^{(\ell)}$ of $p_{S,t}^{(\ell)}$; since plausible tokens vary across depth, each block uses its own candidate set, recorded at rollout.
Let $q_t^{(\ell)}$ denote the student distribution renormalized on $\mathcal{K}_t^{(\ell)}$, and let $z_{S,t}^{(\ell)}(v)=\log p_{S,t}^{(\ell)}(v)$ denote the student's full-vocabulary log-probability, with $z_{B,t}^{(\ell)}$ and $z_{T_m,t}^{(\ell)}$ defined analogously.
Given the fused specialist target $\hat{z}_{T,t}^{(\ell)}$ constructed in \S\ref{subsec:ler}, we define the layer-$\ell$ objective on this candidate set by analogy with the reverse KL in Eq.~\eqref{eq:prelim-opd}.
\begin{equation}
\resizebox{\linewidth}{!}{$
  \displaystyle
  \mathcal{L}_{\mathrm{OPD}}^{(\ell)}(\theta)
  = \mathbb{E}_{x,y}\!\left[
    \frac{1}{|\mathcal{I}|}\sum_{t\in\mathcal{I}}
    \sum_{v\in\mathcal{K}_t^{(\ell)}} q_t^{(\ell)}(v)
    \Big(z_{S,t}^{(\ell)}(v) - \hat{z}_{T,t}^{(\ell)}(v)\Big)
  \right]
$}
\label{eq:layer-opd-loss}
\end{equation}
where $\mathcal{I}$ is the supervised response window.
For training, we use the detached score-function surrogate $\widetilde{\mathcal{L}}_{\mathrm{OPD}}^{(\ell)}$ defined in Appendix~\ref{app:method-details}, Eq.~\eqref{eq:surrogate-layer-loss}.
For each candidate, we detach the full summand in Eq.~\eqref{eq:layer-opd-loss} and use it to scale the gradient of the student's log-probability for that candidate.

\subsection{Fusing Intermediate Teacher Predictions}
\label{subsec:ler}

Given the layer-$\ell$ distillation objective in Eq.~\eqref{eq:layer-opd-loss}, we next construct its intermediate teacher target $\hat{z}_{T,t}^{(\ell)}$ by fusing the predictions $\{z_{T_m,t}^{(\ell)}\}_{m=1}^M$ of all specialists at block $\ell$ and token $t$:
\begin{equation}
  \hat{z}_{T,t}^{(\ell)}(v) = \sum_{m=1}^{M} w_{m,t}^{(\ell)}\,z_{T_m,t}^{(\ell)}(v),
  \qquad v \in \mathcal{K}_t^{(\ell)},
  \label{eq:routed-target}
\end{equation}
where the fusion weights $\{w_{m,t}^{(\ell)}\}_{m=1}^M$ determine each specialist's contribution at this depth.

To determine $w_{m,t}^{(\ell)}$, we adopt the base-relative perspective of \citet{xu2026mopd-router} and evaluate two log-probability shifts on the student's local candidate set $\mathcal{K}_t^{(\ell)}$:
\begin{equation}
  \begin{aligned}
    s_{m,t}^{(\ell)}(v) &= z_{T_m,t}^{(\ell)}(v) - z_{B,t}^{(\ell)}(v), \\
    d_{m,t}^{(\ell)}(v) &= z_{T_m,t}^{(\ell)}(v) - z_{S,t}^{(\ell)}(v),
  \end{aligned}
  \qquad v \in \mathcal{K}_t^{(\ell)}.
  \label{eq:spec-corr}
\end{equation}
Here $s_{m,t}^{(\ell)}$ captures how the predictions of $T_m$ shifted from those of the shared base $B$ during RL, while $d_{m,t}^{(\ell)}$ describes the change $T_m$ proposes to the current student $S$.
We give greater weight to specialists whose proposed updates reinforce the token preferences they acquired through specialization.

As the student's prediction evolves across layers, the tokens it considers most plausible can change.
We therefore measure alignment with a \emph{probability-weighted centered cosine} that emphasizes likely candidates at each depth and captures changes in their relative preferences (Figure~\ref{fig:method}(a)).
\begin{equation}
  c_{m,t}^{(\ell)} =
  \left[\cos_{q_t^{(\ell)}}\!\left(s_{m,t}^{(\ell)}, d_{m,t}^{(\ell)}\right)\right]_+.
  \label{eq:cosine-score}
\end{equation}
Appendix~\ref{app:method-details} gives the formal definition and theoretical justification for this score.

We normalize the scores across retained specialists to obtain the fusion weights $w_{m,t}^{(\ell)}$.
Different combinations of specialists can thus guide the student's prediction for the same token at different depths.

\subsection{Dynamic Selection of Supervised Depths}
\label{subsec:dsp}

The depths at which teacher--student discrepancies concentrate depend on the backbone and domain (\S\ref{subsec:prelim-observations}).
To focus a fixed supervision budget on layers with persistent discrepancies, we use recent distillation losses to select $k$ active blocks $\mathcal{S}_n \subseteq \mathcal{C} \subseteq \{1,\ldots,L-1\}$ at each update $n$.

To construct $\mathcal{S}_n$, we maintain a visit count $N(\ell)$ and an exponential moving average (EMA) score $Q(\ell)$ for each candidate block $\ell\in\mathcal{C}$.
At update $n$, one slot explores the least-visited block $\ell_{\mathrm{exp}}=\arg\min_{\ell\in\mathcal{C}} N(\ell)$ to keep depth statistics current, while the remaining $k-1$ slots exploit the $k-1$ highest-scoring blocks $\mathcal{S}_{\mathrm{exploit}}$ in $\mathcal{C}\setminus\{\ell_{\mathrm{exp}}\}$ ranked by $Q(\ell)$, forming $\mathcal{S}_n=\{\ell_{\mathrm{exp}}\}\cup\mathcal{S}_{\mathrm{exploit}}$ (Figure~\ref{fig:method}(b)).

After each training step $n$, we reuse the surrogate losses computed on microbatches $b$ to update each selected block's EMA score,
\begin{equation}
  Q(\ell) \leftarrow \beta\, Q(\ell) + (1-\beta)\,
  \operatorname{mean}_{b}\big|\widetilde{\mathcal{L}}_{\mathrm{OPD},b}^{(\ell)}\big|.
  \label{eq:dsp-ema}
\end{equation}
We increment $N(\ell) \leftarrow N(\ell) + 1$ for each $\ell\in\mathcal{S}_n$, leaving unselected blocks unchanged.
Because the selector relies solely on online training losses, dynamic depth selection incurs no extra full-vocabulary KL diagnostic passes.
We jointly optimize the mean surrogate loss over $\mathcal{S}_n$ and the output-level objective (Eq.~\eqref{eq:prelim-opd}). Appendix~\ref{app:method-details} details initialization, tie-breaking, and selector hyperparameters.

\definecolor{LMTableGroup}{HTML}{F5F2EE}
\definecolor{LMTableAccent}{HTML}{8A3F1E}
\definecolor{LMTableOurs}{HTML}{FBE9DC}
\newcommand{\lmrecovery}[1]{\textcolor{black!65}{\itshape #1}}

\section{Experimental Setup}
\label{subsec:experimental-setup}

\paragraph{Datasets and Benchmarks.}
For the DeepSeek-R1-Distill-Qwen models, we train on 2,400 prompts, with 800 per domain from DAPO-Math-17k~\citep{yu2025dapo}, DeepCoder-Preview-Dataset~\citep{luo2025deepcoder}, and Rubrics-To-Tokens~\citep{turleingrubrics}; for SmolLM3-3B, we train on a 49,869-prompt balanced multi-domain pool with 16,623 prompts per domain drawn from these three sources.
We evaluate mathematics on AIME24/25~\citep{maa2025aime} and AIMO~\citep{aimo2024validation}, coding on LiveCodeBench v5~\citep{jain2024livecodebench}, CodeContests~\citep{li2022alphacode}, and CodeElo~\citep{quan2025codeelo}, and instruction following on IFEval~\citep{zhou2023ifeval} and IFBench~\citep{pyatkin2025ifbench}.

\paragraph{Models.}
We distill three domain specialists into DeepSeek-R1-Distill-Qwen-1.5B and 7B~\citep{guo2025deepseekr1}, as well as SmolLM3-3B initialized from the Open-MOPD MixSFT model~\citep{gao2026open-mopd}, using specialists derived from each corresponding backbone.

\paragraph{Baselines.}
We compare with domain-routed MOPD (MOPD), which assigns each prompt to its domain teacher~\citep{ma2026mopd}, and three recent multi-teacher methods.
MOPD-Router~\citep{xu2026mopd-router} routes teachers by token-level alignment, Open-MOPD~\citep{gao2026open-mopd} balances supervision across domains, and Latent-MOPD~\citep{fang2026latent-mopd} supervises hidden representations.

\paragraph{Training.}
Methods at each scale share the student initialization, teachers, training pool, and update budget (150 updates at 1.5B and 3B, and 100 at 7B).
We use a learning rate of $10^{-5}$ and sample two on-policy responses per prompt.

\paragraph{Evaluation.}
We average benchmark scores within each domain and weight the three domains equally in the Overall score.
Recovery measures the fraction of the Base-to-Teachers gap closed by distillation.
Mean recovery averages the three domain recoveries, and overall recovery measures recovery of the Overall score.
Teacher identities, training configurations, and evaluation protocols are given in Appendix~\ref{app:experiment-details}.

\section{Main Results}
\label{subsec:main-results}

Table~\ref{tab:main-results} tests how well a single student combines mathematics, coding, and instruction-following capabilities from three specialists at each model scale.

\begin{table*}[t]
    \caption{\textbf{Capability integration across three scales.}
        Rec.\ measures the fraction of the Base-to-Teachers gap closed. All values are percentages.
        Bold marks the best distilled result per summary column. See Appendix~\ref{app:full-results} for full results.}
    \label{tab:main-results}
    \centering
    \begingroup
    \small
    \setlength{\tabcolsep}{3pt}
    \renewcommand{\arraystretch}{1.03}
    \resizebox{\textwidth}{!}{%
    \begin{tabular}{l*{5}{c}@{\hspace{8pt}}*{5}{c}@{\hspace{8pt}}*{4}{c}@{\hspace{10pt}}ccc}
    \toprule
    \multirow{2}{*}{Method} & \multicolumn{5}{c}{Math} & \multicolumn{5}{c}{Coding} & \multicolumn{4}{c}{Instruction Following} & \multicolumn{3}{c}{Aggregate} \\
    \cmidrule(lr){2-6}\cmidrule(lr){7-11}\cmidrule(lr){12-15}\cmidrule(lr){16-18}
    & AIME24 & AIME25 & AIMO & \textbf{Avg.} & Rec.
    & \shortstack{LiveCode\\Bench} & \shortstack{Code\\Contests} & CodeElo & \textbf{Avg.} & Rec.
    & IFEval & IFBench & \textbf{Avg.} & Rec.
    & \textbf{Overall} & \shortstack{Mean\\Rec.} & \shortstack{Overall\\Rec.} \\
    \midrule
    \rowcolor{LMTableGroup}\multicolumn{18}{l}{\textbf{DeepSeek-R1-Distill-Qwen-7B}} \\
    Base & 54.58 & 39.38 & 83.13 & 59.03 &  & 36.38 & 18.07 & 18.38 & 24.28 &  & 62.46 & 17.20 & 39.83 &  & 41.05 &  &  \\
    Teachers & 68.54 & 55.42 & 88.93 & 70.96 &  & 47.22 & 23.11 & 27.97 & 32.77 &  & 71.38 & 19.08 & 45.23 &  & 49.65 &  &  \\
    \arrayrulecolor{black!25}
    \specialrule{0.3pt}{1pt}{1pt}
    \arrayrulecolor{black}
    MOPD & 64.38 & 51.46 & 88.33 & 68.05 & 75.62\% & 47.04 & 22.54 & 26.16 & 31.92 & 89.97\% & 67.10 & 19.58 & 43.34 & 64.95\% & 47.77 & 76.85\% & 78.11\% \\
    MOPD-Router & 64.79 & 48.54 & 89.08 & 67.47 & 70.74\% & 47.58 & 23.71 & 26.04 & 32.44 & 96.21\% & 66.14 & 20.96 & 43.55 & 68.85\% & 47.82 & 78.60\% & 78.72\% \\
    Open-MOPD & 63.12 & 47.92 & 86.14 & 65.73 & 56.14\% & 44.35 & 22.27 & 23.74 & 30.12 & 68.87\% & 69.79 & 21.03 & 45.41 & 103.26\% & 47.09 & 76.09\% & 70.18\% \\
    Latent-MOPD & 66.67 & 51.67 & 88.40 & \textbf{68.91} & \textbf{82.81\%} & 49.01 & 23.03 & 27.14 & 33.06 & 103.49\% & 66.45 & 21.67 & 44.06 & 78.29\% & 48.68 & 88.20\% & 88.67\% \\
    \rowcolor{LMTableOurs}
    \textcolor{LMTableAccent}{\textbf{\methodname{}}} & 64.58 & 50.62 & 88.10 & 67.77 & 73.24\% & 48.30 & 24.20 & 26.72 & \textbf{33.07} & \textbf{103.60\%} & 68.93 & 22.07 & \textbf{45.50} & \textbf{104.98\%} & \textbf{48.78} & \textbf{93.94\%} & \textbf{89.86\%} \\
    \midrule
    \rowcolor{LMTableGroup}\multicolumn{18}{l}{\textbf{DeepSeek-R1-Distill-Qwen-1.5B}} \\
    Base & 30.62 & 21.04 & 63.33 & 38.33 &  & 12.90 & 5.15 & 5.45 & 7.83 &  & 47.67 & 11.76 & 29.71 &  & 25.29 &  &  \\
    Teachers & 48.96 & 34.79 & 80.05 & 54.60 &  & 21.33 & 10.11 & 9.38 & 13.61 &  & 73.78 & 23.93 & 48.85 &  & 39.02 &  &  \\
    \arrayrulecolor{black!25}
    \specialrule{0.3pt}{1pt}{1pt}
    \arrayrulecolor{black}
    MOPD & 43.54 & 30.62 & 75.08 & 49.75 & 70.18\% & 22.94 & 10.19 & 9.38 & 14.17 & 109.75\% & 66.74 & 20.84 & 43.79 & 73.54\% & 35.90 & 84.49\% & 77.29\% \\
    MOPD-Router & 42.50 & 30.62 & 74.92 & 49.35 & 67.73\% & 26.34 & 12.31 & 12.01 & 16.89 & 156.88\% & 64.75 & 18.11 & 41.43 & 61.22\% & 35.89 & 95.28\% & 77.20\% \\
    Open-MOPD & 44.58 & 27.92 & 74.25 & 48.92 & 65.07\% & 20.16 & 9.77 & 9.19 & 13.04 & 90.23\% & 68.15 & 18.36 & 43.26 & 70.76\% & 35.07 & 75.35\% & 71.24\% \\
    Latent-MOPD & 48.33 & 31.46 & 77.48 & \textbf{52.43} & \textbf{86.64\%} & 22.49 & 10.61 & 10.08 & 14.39 & 113.63\% & 67.66 & 19.64 & 43.65 & 72.83\% & 36.82 & 91.03\% & 84.00\% \\
    \rowcolor{LMTableOurs}
    \textcolor{LMTableAccent}{\textbf{\methodname{}}} & 46.25 & 31.25 & 79.07 & 52.19 & 85.19\% & 26.88 & 13.56 & 12.65 & \textbf{17.70} & \textbf{170.93\%} & 67.29 & 20.29 & \textbf{43.79} & \textbf{73.54\%} & \textbf{37.89} & \textbf{109.89\%} & \textbf{91.79\%} \\
    \midrule
    \rowcolor{LMTableGroup}\multicolumn{18}{l}{\textbf{SmolLM3-3B}} \\
    Base & 15.21 & 20.62 & 51.13 & 28.99 &  & 15.72 & 2.61 & 2.88 & 7.07 &  & 70.83 & 22.19 & 46.51 &  & 27.52 &  &  \\
    Teachers & 24.38 & 24.17 & 61.45 & 36.66 &  & 21.86 & 14.58 & 8.49 & 14.98 &  & 80.59 & 27.31 & 53.95 &  & 35.20 &  &  \\
    \arrayrulecolor{black!25}
    \specialrule{0.3pt}{1pt}{1pt}
    \arrayrulecolor{black}
    MOPD & 23.75 & 25.00 & 60.77 & 36.51 & 97.96\% & 21.71 & 10.00 & 6.83 & 12.85 & 73.06\% & 78.26 & 25.36 & 51.81 & 71.22\% & 33.72 & 80.75\% & 80.77\% \\
    MOPD-Router & 24.79 & 22.71 & 61.45 & 36.32 & 95.48\% & 21.11 & 12.84 & 9.56 & 14.50 & 94.02\% & 76.82 & 24.79 & 50.81 & 57.76\% & 33.87 & 82.42\% & 82.78\% \\
    Open-MOPD & 25.21 & 24.38 & 60.39 & \textbf{36.66} & \textbf{99.95\%} & 22.75 & 9.13 & 5.67 & 12.52 & 68.90\% & 78.56 & 26.16 & \textbf{52.36} & \textbf{78.64\%} & 33.85 & 82.49\% & 82.40\% \\
    Latent-MOPD & 22.29 & 26.25 & 59.41 & 35.98 & 91.17\% & 24.10 & 15.30 & 13.85 & \textbf{17.75} & \textbf{135.11\%} & 78.56 & 25.99 & 52.27 & 77.43\% & \textbf{35.34} & \textbf{101.24\%} & \textbf{101.82\%} \\
    \rowcolor{LMTableOurs}
    \textcolor{LMTableAccent}{\textbf{\methodname{}}} & 23.12 & 22.71 & 59.71 & 35.18 & 80.72\% & 23.35 & 13.41 & 11.15 & 15.97 & 112.60\% & 77.71 & 26.07 & 51.89 & 72.30\% & 34.35 & 88.54\% & 88.94\% \\
    \bottomrule
    \end{tabular}%
    }
    \endgroup
\end{table*}

\begin{itemize}[leftmargin=*,noitemsep,topsep=2pt]
    \item \textbf{Extending expert fusion beyond the output layer improves recovery at every scale.}
    \methodname{} retains the output router of MOPD-Router (Appendix~\ref{app:routing-selector-details}) and extends joint specialist guidance to selected intermediate layers.
    This raises overall recovery over MOPD-Router by 14.59, 6.16, and 11.14 percentage points at 1.5B, 3B, and 7B, respectively.
    The largest domain gain varies across backbones, from mathematics at 1.5B (+2.84 points) to coding at 3B (+1.47) and instruction following at 7B (+1.95).

    \item \textbf{\methodname{} leads on all three aggregate metrics on both Qwen backbones.}
    On DeepSeek-R1-Distill-Qwen-1.5B and 7B, the gains over MOPD-Router span all three domains.
    At both scales, \methodname{} ranks first among all methods in Overall score, mean recovery, and overall recovery.
    Compared with Latent-MOPD, the strongest baseline by Overall score on both backbones, \methodname{} raises overall recovery from 84.00\% to 91.79\% at 1.5B and from 88.67\% to 89.86\% at 7B.

    \item \textbf{Students surpass their coding specialists on average at all three scales.}
    The largest margin occurs at 1.5B, where the student outperforms its coding specialist on all three coding benchmarks, averaging 17.70\% against the specialist's 13.61\%.
    The student also exceeds the specialist's coding average by 0.99 percentage points at 3B and 0.30 points at 7B.
\end{itemize}

\section{Further Analysis}
\label{sec:analysis}

To dissect what drives \methodname{} and validate its core design choices, we organize our analysis around three research questions:
\textbf{RQ1:} \emph{Where and how efficiently does dynamic depth selection supervise?} (\S\ref{subsec:adaptive-placement-analysis});
\textbf{RQ2:} \emph{What should intermediate supervision align?} (\S\ref{subsec:intermediate-supervision-analysis}); and
\textbf{RQ3:} \emph{How do specialists fuse across depth?} (\S\ref{subsec:expert-fusion-analysis}).

For the controlled ablations in RQ1 and RQ2, we retain all three mathematics benchmarks and use LiveCodeBench v5 for coding and IFEval for instruction following.
We compute overall recovery on these five benchmarks with the same equal weighting of domains as in the main evaluation (Appendix~\ref{app:evaluation-protocols}).

\subsection{Dynamic Depth Selection Analysis}
\label{subsec:adaptive-placement-analysis}

\begin{figure}[t]
    \centering
    \includegraphics[width=\columnwidth]{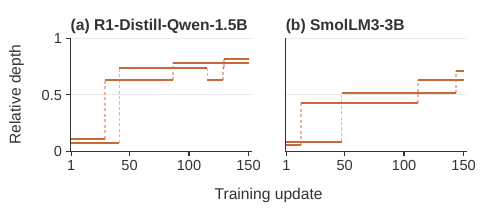}
    \caption{\textbf{Dynamic depth selection over training on two backbones.}
        Horizontal segments mark the two prioritized blocks ($\mathcal{S}_{\mathrm{exploit}}$) at each update, and dashed vertical lines mark replacements.
        The two backbones follow distinct trajectories and settle at different relative depths under the same online selection rule.
        As in Figure~\ref{fig:depth-profiles}, depth is normalized from 0 at the first decoder block to 1 at the output.}
    \label{fig:adaptive-trajectory}
\end{figure}

We first examine how dynamic selection of supervised depths (\S\ref{subsec:dsp}) allocates intermediate updates over training across model families and evaluate its accuracy--efficiency trade-off.
Figure~\ref{fig:adaptive-trajectory} tracks the two blocks prioritized by exploitation ($\mathcal{S}_{\mathrm{exploit}}$ in \S\ref{subsec:dsp}) at each update on the 1.5B and 3B backbones.
Table~\ref{tab:placement-ablation} then evaluates the resulting accuracy and training efficiency on the 1.5B model against \emph{All-Layer} supervision (all candidate blocks at every update) and \emph{Random} selection, which samples the same per-update layer budget uniformly at random with all other training settings held fixed (\S\ref{subsec:experimental-setup}).

\begin{table}[t]
    \caption{\textbf{Depth selection at 1.5B under matched hardware and update budgets.}
        Scores and recovery are percentages. Bold marks the best value per column.}
    \label{tab:placement-ablation}
    \centering
    \small
    \setlength{\tabcolsep}{3.5pt}
    \renewcommand{\arraystretch}{1.12}
    \resizebox{\columnwidth}{!}{%
        \begin{tabular}{lcccccc}
        \toprule
        Selection & Math & Coding & IF & Overall Rec. & GPU-h & tok/s/GPU \\
        \midrule
        All-Layer & 51.70 & 25.81 & 66.52 & 88.82 & 18.25 & 347 \\
        Random & 50.40 & 26.25 & 66.23 & 86.57 & \textbf{10.93} & \textbf{585} \\
        \rowcolor{LMTableOurs}
        \textcolor{LMTableAccent}{\textbf{Dynamic}} & \textbf{52.19} & \textbf{26.88} & \textbf{67.29} & \textbf{93.42} & 11.00 & 576 \\
        \bottomrule
        \end{tabular}%
    }
\end{table}

\begin{itemize}[leftmargin=*,noitemsep,topsep=2pt]
    \item \textbf{Dynamic selection prioritizes different intermediate depths across the two backbones.}
    The selector initially prioritizes two early blocks on both backbones (Figure~\ref{fig:adaptive-trajectory}).
    On 1.5B, the final two blocks are near normalized depth 0.8. On 3B, the selector prioritizes blocks near 0.4--0.5 for most of training and ends near 0.6--0.7.
    The prioritized depths overlap regions of elevated teacher--student forward KL in the output-only runs (Figure~\ref{fig:depth-profiles}), with the difference between backbones most apparent in Math and Coding.
    Dynamic selection identifies these depths using the intermediate losses already computed during training, without extra full-vocabulary KL passes.

    \item \textbf{Dynamic selection outperforms random selection at comparable cost and full-depth supervision at lower cost.}
    In Table~\ref{tab:placement-ablation}, Dynamic achieves the highest score in every domain and the best overall recovery at 93.42\%.
    At matched per-update budget and virtually identical compute, loss-driven selection outperforms Random by 6.85 percentage points in overall recovery.
    Compared with supervising all candidate layers at every update, Dynamic raises overall recovery by 4.60 percentage points while cutting GPU-hours by 39.7\% and increasing throughput by $1.66\times$, confirming that focusing updates on high-discrepancy depths is both faster and more effective than uniform full-depth supervision.
\end{itemize}

\subsection{Intermediate Supervision Analysis}
\label{subsec:intermediate-supervision-analysis}


The gains from dynamic depth selection raise the question of what the intermediate loss should measure.
In \methodname{}, this loss both supervises the student and guides the selection of layers for subsequent updates (\S\ref{subsec:dsp}).
Its formulation may therefore affect both the quality and the placement of intermediate supervision.

We compare two supervision targets at the 1.5B and 7B scales.
\emph{Token Prediction} aligns the student's intermediate next-token predictions with the specialists' fused predictions (\S\ref{subsec:overall-objective}--\ref{subsec:ler}).
\emph{Hidden State} instead minimizes the mean squared error between the $L_2$-normalized hidden states of the student and the domain specialist~\citep{fang2026latent-mopd}.
To examine how the supervision target interacts with depth selection, we evaluate both targets under \emph{All-Layer} supervision and \emph{Dynamic} selection, holding other training settings fixed (Table~\ref{tab:supervision-target-ablation}).
Under \emph{Dynamic} selection, each target's own loss guides the selector.

\begin{table}[t]
    \caption{\textbf{Intermediate supervision targets.}
        Bold marks the higher score (\%) for each model and selection strategy.}
    \label{tab:supervision-target-ablation}
    \centering
    \small
    \setlength{\tabcolsep}{4.5pt}
    \renewcommand{\arraystretch}{1.12}
    \resizebox{\columnwidth}{!}{%
        \begin{tabular}{llcccc}
        \toprule
        Model & Supervision Target & Math & Coding & IF & Overall Rec. \\
        \midrule
        \rowcolor{LMTableGroup}\multicolumn{6}{l}{\textbf{All-Layer}} \\
        1.5B & Hidden State & 50.09 & 25.27 & 64.91 & 81.41 \\
        1.5B & Token Prediction & \textbf{51.70} & \textbf{25.81} & \textbf{66.52} & \textbf{88.82} \\
        \arrayrulecolor{black!25}\specialrule{0.3pt}{1pt}{1pt}\arrayrulecolor{black}
        7B & Hidden State & \textbf{67.64} & \textbf{47.67} & 67.74 & 79.43 \\
        7B & Token Prediction & 66.88 & 47.04 & \textbf{69.16} & \textbf{79.53} \\
        \midrule
        \rowcolor{LMTableGroup}\multicolumn{6}{l}{\textbf{Dynamic}} \\
        1.5B & Hidden State & 51.31 & 25.45 & 64.77 & 83.90 \\
        \rowcolor{LMTableOurs}
        \textcolor{LMTableAccent}{\textbf{1.5B}} & \textcolor{LMTableAccent}{\textbf{Token Prediction}} & \textbf{52.19} & \textbf{26.88} & \textbf{67.29} & \textbf{93.42} \\
        \arrayrulecolor{black!25}\specialrule{0.3pt}{1pt}{1pt}\arrayrulecolor{black}
        7B & Hidden State & \textbf{67.86} & 46.77 & 68.14 & 78.57 \\
        \rowcolor{LMTableOurs}
        \textcolor{LMTableAccent}{\textbf{7B}} & \textcolor{LMTableAccent}{\textbf{Token Prediction}} & 67.77 & \textbf{48.30} & \textbf{68.93} & \textbf{85.57} \\
        \bottomrule
        \end{tabular}%
    }
\end{table}

\begin{itemize}[leftmargin=*,noitemsep,topsep=2pt]
    \item \textbf{Prediction-space distillation consistently outperforms hidden-state alignment across scales.}
    In Table~\ref{tab:supervision-target-ablation}, Token Prediction outperforms Hidden State in overall recovery across both selection regimes and model scales.
    Under Dynamic selection, it raises overall recovery by 9.52 percentage points at 1.5B and 7.00 points at 7B.
    Under All-Layer supervision, it likewise yields a 7.41-point gain at 1.5B and remains ahead at 7B.
    The shared vocabulary lets specialists contribute to a single next-token target at each supervised depth, so the student can learn from their combined guidance directly in prediction space.
    
    \item \textbf{Dynamic depth selection and prediction-space supervision reinforce each other.}
    Pairing Dynamic selection with Token Prediction achieves the highest overall recovery at both scales, improving over All-Layer Token Prediction by 4.60 percentage points at 1.5B and 6.04 points at 7B.
    This synergy is clearest at 7B: changing only the supervision target or only the selection strategy keeps overall recovery near 79\%, whereas combining both raises it to 85.57\%.
    Prediction-space losses provide a cleaner discrepancy signal for the selector than hidden-state MSE, while dynamic selection concentrates those updates on the most informative depths.
\end{itemize}

\subsection{Depthwise Expert Fusion Analysis}
\label{subsec:expert-fusion-analysis}

\begin{figure*}[t]
    \centering
    \begin{subfigure}[t]{0.49\textwidth}
        \centering
        \includegraphics[width=\textwidth]{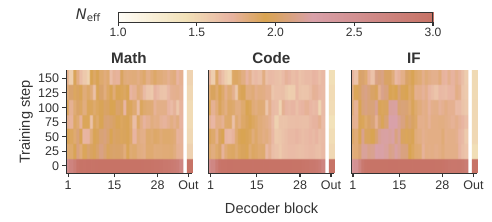}
        \caption{Mean per-token effective expert count ($N_{\mathrm{eff}} = 1/\sum_m w_m^2$) over training.}
        \label{fig:expert-participation}
    \end{subfigure}
    \hfill
    \begin{subfigure}[t]{0.49\textwidth}
        \centering
        \includegraphics[width=\textwidth]{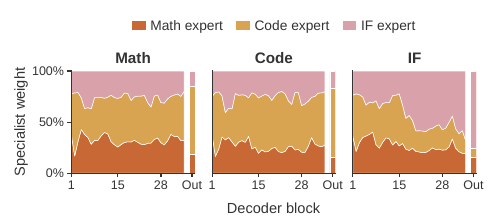}
        \caption{Mean specialist weight composition across depth at the end of training.}
        \label{fig:expert-composition}
    \end{subfigure}
    \caption{\textbf{Depthwise multi-expert fusion and specialist composition across domains.}
        (a)~After the initial steps, intermediate routing sustains multi-expert fusion across depth, whereas the output layer (\texttt{Out}) is markedly more concentrated.
        (b)~All three domains share a balanced specialist mixture in early blocks before diverging into domain-specific compositions in deeper blocks and at the output.}
    \label{fig:expert-fusion}
\end{figure*}

To understand how intermediate teacher fusion (\S\ref{subsec:ler}) organizes multi-teacher guidance inside the network, we evaluate the intermediate fusion weights offline across all decoder blocks on Math, Code, and IF inputs, alongside the separate output-layer router (\texttt{Out}).
We track two complementary views: the per-token \emph{effective expert count}, $N_{\mathrm{eff}} = 1 / \sum_{m=1}^{M} w_m^2 \in [1, M]$, averaged over active tokens throughout training (Figure~\ref{fig:expert-fusion}a), and the mean specialist weight composition across depth at the end of training (Figure~\ref{fig:expert-fusion}b).

\begin{itemize}[leftmargin=*,noitemsep,topsep=2pt]
    \item \textbf{Intermediate routing sustains per-token multi-expert fusion across depth.}
    In Figure~\ref{fig:expert-participation}, all three specialists participate nearly uniformly at initialization with $N_{\mathrm{eff}} \approx 2.9$.
    Once distillation begins, intermediate layers quickly settle into a stable multi-expert regime, maintaining $N_{\mathrm{eff}} \approx 1.7$--$1.9$ throughout training with 67--72\% of active tokens combining multiple specialists simultaneously.
    By contrast, the output layer is markedly more concentrated at $N_{\mathrm{eff}} \approx 1.5$, with fewer than half of active tokens mixing specialists.
    Intermediate fusion thus neither collapses to single-teacher selection nor merely mirrors output-level routing.

    \item \textbf{Domains share balanced early mixtures before diverging into specialized compositions at depth.}
    Figure~\ref{fig:expert-composition} shows how specialist weights evolve across the network.
    In the earliest blocks, all three domains exhibit nearly identical, balanced mixtures across the Math, Code, and IF specialists.
    Toward deeper layers, however, the compositions separate sharply by domain: IF inputs shift heavily toward the IF specialist, reaching 75.8\% at \texttt{Out}; Code inputs increasingly favor the Code specialist, reaching 67.8\% at \texttt{Out}; and Math inputs combine sustained Math-specialist weight with strong Code-specialist support, reflecting shared reasoning structure between the two domains.
    Across all three domains, the output layer exhibits a distinctly sharper mixture than the interior blocks, underscoring why a single output-level or prompt-level router cannot capture how specialist relevance shifts across depth.
\end{itemize}

\section{Related Work}
\label{sec:related-work}

\paragraph{On-Policy Distillation.}
Knowledge distillation transfers teacher capabilities through generated sequences or predictive distributions~\citep{kim2016seqkd,hinton2015distilling}.
To address the mismatch between fixed training demonstrations and prefixes encountered during generation~\citep{bengio2015scheduled-sampling}, on-policy distillation (OPD) queries teachers along student-generated trajectories for token-level feedback~\citep{agarwal2024gkd,gu2024minillm,li2026rethinking-opd}.
Beyond matching final-output distributions, representation-based OPD extends supervision to hidden states and adjusts its balance with output distillation over training~\citep{yang2026oprd,yang2026lastopd}.
Internal supervision can also operate in prediction space, where matching layer-to-layer changes in teacher and student log-probabilities provides targets for how the student's predictions evolve across depth~\citep{you2026optd}.

\paragraph{Multi-Teacher On-Policy Distillation.}
Multi-teacher on-policy distillation (MOPD) integrates several specialists into one student through feedback on student-generated responses, with domain-based assignment linking each prompt to its specialist~\citep{ma2026mopd}.
Under this assignment, domain-level methods adjust optimization budgets or sampling proportions to account for unequal token contributions and different rates of student convergence~\citep{gao2026open-mopd,sun2026d3-mopd}.
Complementary to domain-level allocation, token-level routing selects and weights specialist guidance using final-output predictions, allowing different tokens in one response to receive different expert mixtures~\citep{xu2026mopd-router,yin2026h-opd}.
Beyond output supervision, representation-based MOPD uses hidden-state targets from each prompt's assigned expert, with teacher-specific schedules shifting supervision from representations toward output predictions~\citep{fang2026latent-mopd}.

\section{Conclusion}
\label{sec:conclusion}

Unifying independently trained RL specialists requires guiding how predictions form inside the network, not matching final outputs alone.
Because RL-induced expertise concentrates at intermediate depths where output-only distillation leaves persistent gaps, we introduced \methodname{} to bring multi-teacher distillation into internal prediction space.
Through native language-modeling heads, \methodname{} fuses specialists per token by base-relative alignment and allocates updates online to high-discrepancy layers from training losses alone.
Across two model families and three scales, it consistently outperforms output-only baselines, recovers roughly 90\% of the base-to-specialist gap, and exceeds the coding specialist on average at every scale, while dynamic depth selection surpasses full-depth supervision at 39.7\% lower compute.

Our analyses clarify why this design is effective: intermediate layers sustain richer multi-expert collaboration than final outputs, shifting from shared early mixtures to domain-specific compositions in deeper blocks, while prediction-space losses naturally identify where supervision matters most.
More broadly, capability integration need not wait until the final output; complementary specialists can jointly shape each next-token prediction across depth to realize a \emph{fusion of minds} within a single model.
Extending this depthwise paradigm to larger specialist pools and wider post-training regimes offers a compute-efficient foundation for unified generalist models.

\bibliographystyle{unsrtnat}
\bibliography{example_paper}

\onecolumn
\appendix

\newcommand{\hfmodel}[2]{\href{https://huggingface.co/#2}{\texttt{#1}}}

\section{Method Implementation and Fisher Geometry}
\label{app:method-details}

This section provides the complete training procedure of \methodname{} (\S\ref{app:algorithm}), the exact surrogate loss, specialist retention gates, and dynamic selector mechanics (\S\ref{app:routing-selector-details}), and a Fisher-geometric derivation showing why probability-weighted centered alignment is the natural routing metric in prediction space (\S\ref{app:fisher-geometry}).

\subsection{Training Algorithm}
\label{app:algorithm}

Algorithm~\ref{alg:depth-mopd} summarizes one training run of \methodname{}.
At each update $n$, the online selector first chooses $k$ active intermediate blocks $\mathcal{S}_n = \{\ell_{\mathrm{exp}}\} \cup \mathcal{S}_{\mathrm{exploit}}$ from the candidate set $\mathcal{C} = \{2,\dots,L-1\}$ using only historical intermediate loss statistics.
During on-policy rollout, the student generates trajectories $y \sim \pi_\theta^S(\cdot \mid x)$ and records its layer-specific top-$K$ candidate sets $\mathcal{K}_t^{(\ell)}$ at the selected intermediate depths $\mathcal{S}_n$ and at the final output layer $L$.
All specialists $\{T_m\}_{m=1}^M$ and the shared base model $B$ are then evaluated on these frozen candidate sets using native language-modeling heads, forming fused intermediate targets via $q_t^{(\ell)}$-weighted base-relative alignment and output targets via cosine routing.
Finally, the student parameters $\theta$ are updated by jointly optimizing the output-layer objective and the mean intermediate objective over $\mathcal{S}_n$, and the resulting online losses update the selector's exponential moving average (EMA) scores with zero extra diagnostic passes.

\begin{algorithm}[t]
\caption{\methodname{}: Multi-Teacher On-Policy Distillation across Dynamic Depth}
\label{alg:depth-mopd}
\begin{algorithmic}[1]
\REQUIRE Shared base model $B$, domain specialists $\{T_m\}_{m=1}^M$, student $S$ initialized at $\theta$, candidate blocks $\mathcal{C}=\{2,\dots,L-1\}$, active intermediate budget $k$, candidate size $K$, EMA decay $\beta$, total updates $N_{\mathrm{tot}}$.
\ENSURE Unified student parameters $\theta$.
\STATE Initialize selector scores $Q(\ell) \leftarrow 0$ and visit counts $N(\ell) \leftarrow 0$ for all $\ell \in \mathcal{C}$.
\FOR{update $n = 1, \dots, N_{\mathrm{tot}}$}
    \IF{$n = 1$ and initial block override $\mathcal{S}_{\mathrm{init}}$ is specified}
        \STATE $\mathcal{S}_n \leftarrow \mathcal{S}_{\mathrm{init}}$
    \ELSE
        \STATE Select exploration block $\ell_{\mathrm{exp}} \leftarrow \arg\min_{\ell \in \mathcal{C}} N(\ell)$ \hfill \COMMENT{ascending $\ell$ on ties}
        \STATE Select top-$(k-1)$ exploitation blocks $\mathcal{S}_{\mathrm{exploit}} \subseteq \mathcal{C}\setminus\{\ell_{\mathrm{exp}}\}$ ranked by $Q(\ell)$ \hfill \COMMENT{fewer visits, then ascending $\ell$ on ties}
        \STATE $\mathcal{S}_n \leftarrow \{\ell_{\mathrm{exp}}\} \cup \mathcal{S}_{\mathrm{exploit}}$
    \ENDIF
    \STATE Increment $N(\ell) \leftarrow N(\ell) + 1$ for all $\ell \in \mathcal{S}_n$.
    \STATE Sample prompt batch $\{x\}$ and generate on-policy student responses $y \sim \pi_\theta^S(\cdot \mid x)$.
    \FOR{each supervised depth $\ell \in \mathcal{S}_n \cup \{L\}$ and supervised token position $t$}
        \STATE Record frozen top-$K$ candidate set $\mathcal{K}_t^{(\ell)}$ of $p_{S,t}^{(\ell)}$ and full-vocabulary log-probabilities $z_{B,t}^{(\ell)}, \{z_{T_m,t}^{(\ell)}\}_{m=1}^M$ on $\mathcal{K}_t^{(\ell)}$.
    \ENDFOR
    \STATE Compute output-layer routing scores $\{c_{m,t}^{(L)}\}_{m=1}^M$ via Eq.~\eqref{eq:final-cosine-score}, fused output target $\hat{z}_{T,t}^{(L)}$, and active mask $\tilde{m}_t$.
    \FOR{each minibatch update on $\theta$}
        \FOR{each active depth $\ell \in \mathcal{S}_n$ and active token $t$ ($\tilde{m}_t = 1$)}
            \STATE Evaluate student candidate distribution $q_t^{(\ell)} = \operatorname{softmax}_{v \in \mathcal{K}_t^{(\ell)}}\!\big(\operatorname{sg}[z_{S,t}^{(\ell)}(v)]\big)$.
            \STATE Compute shifts $s_{m,t}^{(\ell)} = z_{T_m,t}^{(\ell)} - z_{B,t}^{(\ell)}$ and $d_{m,t}^{(\ell)} = z_{T_m,t}^{(\ell)} - \operatorname{sg}[z_{S,t}^{(\ell)}]$ on $\mathcal{K}_t^{(\ell)}$ for $m=1,\dots,M$.
            \STATE Compute gated $q_t^{(\ell)}$-weighted scores $\tilde{c}_{m,t}^{(\ell)} = r_{m,t}^{(\ell)} c_{m,t}^{(\ell)}$ via Eqs.~\eqref{eq:cosine-score} and~\eqref{eq:retention}, normalize $w_{m,t}^{(\ell)}$, and form $\hat{z}_{T,t}^{(\ell)}$.
        \ENDFOR
        \STATE Compute $\mathcal{L}_{\mathrm{OPD}}^{(L)}(\theta)$ on full responses and $\widetilde{\mathcal{L}}_{\mathrm{OPD}}^{(\ell)}(\theta)$ via Eq.~\eqref{eq:surrogate-layer-loss} for each $\ell \in \mathcal{S}_n$.
        \STATE Update $\theta$ using $\nabla_\theta \mathcal{L}_{\mathrm{total}}(\theta)$, where $\mathcal{L}_{\mathrm{total}}(\theta) = \mathcal{L}_{\mathrm{OPD}}^{(L)}(\theta) + \frac{1}{k}\sum_{\ell \in \mathcal{S}_n} \widetilde{\mathcal{L}}_{\mathrm{OPD}}^{(\ell)}(\theta)$.
    \ENDFOR
    \STATE Update $Q(\ell) \leftarrow \beta\, Q(\ell) + (1-\beta)\,\operatorname{mean}_{b}\big|\widetilde{\mathcal{L}}_{\mathrm{OPD},b}^{(\ell)}\big|$ over all microbatches $b$ of update $n$ for each $\ell \in \mathcal{S}_n$.
\ENDFOR
\end{algorithmic}
\end{algorithm}

\subsection{Layerwise Objective, Routing Gates, and Selector Mechanics}
\label{app:routing-selector-details}

\paragraph{Detached Score-Function Surrogate and Masked Reduction.}
We use $K=16$ student candidates per supervised depth and $k=3$ active intermediate blocks per update, with selector EMA decay $\beta=0.9$.
Candidate token IDs $\mathcal{K}_t^{(\ell)}$ are recorded from the student during rollout generation and held fixed throughout the subsequent optimization minibatches.
To avoid materializing full $[B, k, T, |\mathcal{V}|]$ probability tensors across multiple depths, full-vocabulary log-partition normalization ($\log\sum_{v'\in\mathcal{V}}\exp(u_{t}^{(\ell)}(v'))$) is streamed in token chunks of 32 positions before gathering candidate log-probabilities, with gradient checkpointing during the actor backward pass.
Let $\operatorname{sg}[\cdot]$ denote the stop-gradient operator and $\tilde{m}_t \in \{0,1\}$ denote the active intermediate token mask defined below.
For the layer-$\ell$ objective in Eq.~\eqref{eq:layer-opd-loss}, we optimize the detached score-function surrogate
\begin{equation}
  \widetilde{\mathcal{L}}_{\mathrm{OPD}}^{(\ell)}(\theta)
  = \frac{1}{\sum_{t} \tilde{m}_t} \sum_{t} \tilde{m}_t
    \sum_{v \in \mathcal{K}_t^{(\ell)}}
    \operatorname{sg}\!\Big[q_t^{(\ell)}(v)\big(z_{S,t}^{(\ell)}(v) - \hat{z}_{T,t}^{(\ell)}(v)\big)\Big]\, z_{S,t}^{(\ell)}(v),
  \label{eq:surrogate-layer-loss}
\end{equation}
so that candidate weights $q_t^{(\ell)}$ and fused targets $\hat{z}_{T,t}^{(\ell)}$ act as fixed coefficients while gradients propagate cleanly through the student's layer-$\ell$ log-probabilities $z_{S,t}^{(\ell)}$ (into both block-$\ell$ representations and the shared language-modeling head).
The intermediate window $\mathcal{I}$ covers the last 2,000 response positions (or the full response when shorter), whereas $\mathcal{L}_{\mathrm{OPD}}^{(L)}$ supervises all response positions.
The total policy objective sums $\mathcal{L}_{\mathrm{OPD}}^{(L)}(\theta)$ with the unweighted mean $\frac{1}{k}\sum_{\ell \in \mathcal{S}_n} \widetilde{\mathcal{L}}_{\mathrm{OPD}}^{(\ell)}(\theta)$ (auxiliary coefficient $1.0$).

\paragraph{Probability-Weighted Centered Cosine.}
At intermediate block $\ell$ and token $t$, write $\mathcal{K}=\mathcal{K}_t^{(\ell)}$ and $q=q_t^{(\ell)}$ for the student's candidate set and conditional distribution.
For two shifts $a,b$ on $\mathcal{K}$, let $\bar a=\mathbb{E}_{v\sim q}[a(v)]$ and define $\bar b$ analogously.
The cosine in Eq.~\eqref{eq:cosine-score} uses the weighted centered inner product $\langle a,b\rangle_q$ and its associated norm $\|a\|_q=\sqrt{\langle a,a\rangle_q}$.
\[
  \langle a,b\rangle_q = \sum_{v\in\mathcal{K}} q(v)\,(a(v)-\bar a)(b(v)-\bar b),
  \qquad
  \cos_q(a,b) = \frac{\langle a,b\rangle_q}{\|a\|_q\,\|b\|_q}.
\]
We take the positive part $[u]_+=\max(u,0)$ of this cosine for retained specialists and assign zero to all others.

\paragraph{Specialist Retention at Intermediate Layers.}
We retain specialist $T_m$ only when the weighted covariance of its two shifts (Eq.~\eqref{eq:spec-corr}) and both weighted norms exceed their respective thresholds.
\begin{equation}
  r_{m,t}^{(\ell)} = \mathbb{I}\!\left[
  \langle s_{m,t}^{(\ell)}, d_{m,t}^{(\ell)} \rangle_{q_t^{(\ell)}} > \epsilon_{\mathrm{align}}
  \;\wedge\; \|s_{m,t}^{(\ell)}\|_{q_t^{(\ell)}} > \epsilon_{\mathrm{norm}}
  \;\wedge\; \|d_{m,t}^{(\ell)}\|_{q_t^{(\ell)}} > \epsilon_{\mathrm{norm}}\right].
  \label{eq:retention}
\end{equation}
The gated alignment score is $\tilde{c}_{m,t}^{(\ell)} = r_{m,t}^{(\ell)} c_{m,t}^{(\ell)}$, with $c_{m,t}^{(\ell)}$ clamped to $[0,1]$ and fusion weights $w_{m,t}^{(\ell)} = \tilde{c}_{m,t}^{(\ell)} / \max\!\big(\sum_{j=1}^M \tilde{c}_{j,t}^{(\ell)}, \epsilon_{\mathrm{norm}}\big)$.
Whenever $\sum_{j=1}^M \tilde{c}_{j,t}^{(\ell)} = 0$ (no specialist retained), the target falls back to $\operatorname{sg}[z_{S,t}^{(\ell)}]$, yielding an exact zero update at $(\ell, t)$.
We set $\epsilon_{\mathrm{align}}=10^{-6}$ and $\epsilon_{\mathrm{norm}}=10^{-8}$ across all models and domains, without tuning.

\paragraph{Final-Layer Routing and Active Token Mask.}
At the final output layer ($\ell=L$), we retain the standard unweighted cosine router of \citet{xu2026mopd-router} on the raw shifts $s_{m,t}^{(L)}, d_{m,t}^{(L)}$ over $\mathcal{K}_t^{(L)}$:
\begin{equation}
  c_{m,t}^{(L)} = r_{m,t}^{(L)}\,
  \frac{\langle s_{m,t}^{(L)}, d_{m,t}^{(L)} \rangle}
       {\max\!\big(\|s_{m,t}^{(L)}\|_2\,\|d_{m,t}^{(L)}\|_2,\, \epsilon_{\mathrm{norm}}\big)},
  \label{eq:final-cosine-score}
\end{equation}
where $r_{m,t}^{(L)}$ applies the threshold conditions of Eq.~\eqref{eq:retention} to the Euclidean inner product and norms.
To ensure consistent token coverage between output and interior objectives, intermediate supervision is applied to positions within $\mathcal{I}$ that also receive active output-layer guidance, giving the mask $\tilde{m}_t = \mathbb{I}[t \in \mathcal{I}]\,\mathbb{I}\!\big[\sum_{j=1}^M c_{j,t}^{(L)} > 0\big]$.

\paragraph{Selector Initialization and Tie-Breaking.}
Throughout the paper and appendix, decoder blocks use 1-based indexing $\ell \in \{1,\dots,L\}$, where $\ell=L$ is the final block ($L=28$ for DeepSeek-R1-Distill-Qwen-1.5B/7B and $L=36$ for SmolLM3-3B).
The candidate pool $\mathcal{C}=\{2,\dots,L-1\}$ spans blocks 2--27 on Qwen backbones and blocks 2--35 on SmolLM3-3B, omitting the first block (where specialist divergence from $B$ is near zero; Figure~\ref{fig:depth-profiles}) and the always-supervised final block $L$.
All scores $Q(\ell)$ and visit counts $N(\ell)$ start at zero.
At update $n=1$, \methodname{} initializes $\mathcal{S}_1$ at blocks $\{2,3,4\}$ on the 1.5B and 3B backbones and at blocks $\{25,26,27\}$ on the 7B backbone (matching the deeper initial discrepancy concentration of the 7B specialists).
This initialization overrides only $n=1$; all subsequent updates $n \ge 2$ follow the identical online rule over $\mathcal{C}$.
Exploration ties in $\arg\min_{\ell \in \mathcal{C}} N(\ell)$ are broken by ascending block index; exploitation ties in $Q(\ell)$ prefer fewer visits $N(\ell)$, followed by ascending block index.
For each microbatch $b$, we record the absolute value of the surrogate loss in Eq.~\eqref{eq:surrogate-layer-loss} for each selected block.
We average these magnitudes across all microbatches in both PPO minibatches of the rollout batch and update $Q(\ell)$ once via Eq.~\eqref{eq:dsp-ema}.
We save $\{Q(\ell), N(\ell), \mathcal{S}_n\}$ with each model checkpoint for exact state resumption.

\subsection{Fisher-Geometric Interpretation of Probability-Weighted Alignment}
\label{app:fisher-geometry}

\paragraph{Why Center the Shifts?}
Consider a candidate set of two tokens with equal conditional student probabilities $q=(0.5,0.5)$.
Suppose the specialist's shift from the base is $s_m=(0.4,0.2)$ and its proposed shift for the student is $d_m=(0.2,0.4)$.
Each shift raises the full-vocabulary log-probabilities of both candidates, and the ordinary cosine in Eq.~\eqref{eq:final-cosine-score} is $0.8$.
Yet $s_m$ increases the log odds of the first token relative to the second by $0.2$, while $d_m$ decreases them by $0.2$.
Subtracting each shift's mean gives $(0.1,-0.1)$ and $(-0.1,0.1)$, whose cosine is $-1$.
The specialist therefore receives an alignment score of zero in Eq.~\eqref{eq:cosine-score}.

\paragraph{Connection to the Distillation Update.}
The same distinction appears in the gradient of the detached surrogate in Eq.~\eqref{eq:surrogate-layer-loss}.
We decompose each logit update into a component that changes relative preferences within the candidate set (\emph{shape}) and a component associated with the total probability assigned to the set (\emph{mass}).
We then show that the $q$-weighted centered cosine compares the shape components of the specialist's proposed update and its difference from the base model's proposed update under the dual Fisher metric.

Fix a supervised depth $\ell$ and active token $t$, and suppress $(\ell), t$ for brevity.
Let $u_S \in \mathbb{R}^{|\mathcal{V}|}$ denote the student's pre-softmax vocabulary logits (at temperature $1$), $p_S = \operatorname{softmax}(u_S)$ its full-vocabulary distribution, and $z_S = \log p_S$.
On the frozen candidate set $\mathcal{K} \subset \mathcal{V}$ of total student mass $m_{\mathcal{K}} = \sum_{v \in \mathcal{K}} p_S(v)$, the conditional candidate distribution is $q(v) = p_S(v) / m_{\mathcal{K}}$ for $v \in \mathcal{K}$.
Let $\operatorname{embed}_{\mathcal{K}}: \mathbb{R}^{|\mathcal{K}|} \to \mathbb{R}^{|\mathcal{V}|}$ zero-pad vectors outside $\mathcal{K}$, and set $e_q = \operatorname{embed}_{\mathcal{K}}(q)$.

\begin{proposition}[Fisher-Geometric Equivalence of $q$-Weighted Alignment]
\label{prop:fisher-cosine}
Consider the single-target detached surrogate loss $\ell_m(u_S) = \sum_{v\in\mathcal{K}} \operatorname{sg}\!\big[q(v)(z_S(v) - z_{T_m}(v))\big] z_S(v)$ toward specialist $T_m$, and let $\ell_B(u_S)$ be defined analogously toward the shared base $B$.
\begin{enumerate}[leftmargin=*,noitemsep,topsep=2pt]
    \item The negative logit gradient $g_m = -\nabla_{u_S} \ell_m(u_S)$ decomposes into two zero-sum components that are orthogonal under the pseudoinverse $F(p_S)^+$ of the categorical Fisher information matrix $F(p_S) = \operatorname{diag}(p_S) - p_S p_S^\top$:
    \begin{equation}
      g_m = \underbrace{\operatorname{embed}_{\mathcal{K}}\!\big(q \odot (d_m - \bar{d}_m)\big)}_{g_m^{\mathrm{shape}}}
          + \underbrace{\bar{d}_m\,(e_q - p_S)}_{g_m^{\mathrm{mass}}},
      \label{eq:shape-mass-decomp}
    \end{equation}
    where $d_m = z_{T_m} - z_S$ on $\mathcal{K}$, $\bar{d}_m = \mathbb{E}_{v\sim q}[d_m(v)]$, and $g_m^{\mathrm{shape}}$ is the exact negative logit gradient of the candidate-conditional reverse KL divergence $D_{\mathrm{KL}}(q_S \,\|\, q_{T_m})$.
    \item Let $h_m = g_m - g_B$ denote the base-relative update differential at the current student $S$, with intra-candidate shape component $h_m^{\mathrm{shape}} = g_m^{\mathrm{shape}} - g_B^{\mathrm{shape}}$. Under the dual Fisher inner product $\langle x, y \rangle_{F^+} = \sum_{v \in \mathcal{V}} x(v)y(v)/p_S(v)$ on zero-sum logit gradients, the rectified Fisher cosine between $h_m^{\mathrm{shape}}$ and $g_m^{\mathrm{shape}}$ equals Eq.~\eqref{eq:cosine-score}:
    \begin{equation}
      \left[\frac{\langle h_m^{\mathrm{shape}},\, g_m^{\mathrm{shape}} \rangle_{F^+}}
                 {\|h_m^{\mathrm{shape}}\|_{F^+}\,\|g_m^{\mathrm{shape}}\|_{F^+}}\right]_+
      = \left[\frac{\operatorname{Cov}_{q}(s_m, d_m)}
                   {\sqrt{\operatorname{Var}_{q}(s_m)\,\operatorname{Var}_{q}(d_m)}}\right]_+
      = \left[\frac{\langle s_m, d_m \rangle_{q}}
                   {\|s_m\|_{q}\,\|d_m\|_{q}}\right]_+
      = c_m.
      \label{eq:fisher-equivalence}
    \end{equation}
\end{enumerate}
\end{proposition}

\begin{proof}
Using $\partial z_S(v) / \partial u_S(v') = \delta_{v,v'} - p_S(v')$ and $\sum_{v\in\mathcal{K}} q(v) = 1$, differentiating $-\ell_m(u_S)$ gives
$g_m = \sum_{v\in\mathcal{K}} q(v) d_m(v)(\mathbf{e}_v - p_S) = \operatorname{embed}_{\mathcal{K}}(q \odot d_m) - \bar{d}_m p_S$.
Adding and subtracting $\bar{d}_m e_q$ yields Eq.~\eqref{eq:shape-mass-decomp}.
Both terms sum to zero over $\mathcal{V}$, so they lie in $\operatorname{ker}(\mathbf{1}^\top) = \operatorname{range}(F(p_S))$, where $F(p_S)\,\operatorname{diag}(p_S)^{-1} x = x - p_S(\mathbf{1}^\top x) = x$, confirming $x^\top F(p_S)^+ y = \sum_{v\in\mathcal{V}} x(v)y(v)/p_S(v)$.
Because $g_m^{\mathrm{shape}}(v) = 0$ for $v \notin \mathcal{K}$ while $e_q(v) - p_S(v) = q(v)(1 - m_{\mathcal{K}})$ and $p_S(v) = m_{\mathcal{K}} q(v)$ for $v \in \mathcal{K}$, we have
$\langle g_m^{\mathrm{shape}}, g_m^{\mathrm{mass}} \rangle_{F^+} = \frac{\bar{d}_m(1-m_{\mathcal{K}})}{m_{\mathcal{K}}} \sum_{v\in\mathcal{K}} q(v)(d_m(v)-\bar{d}_m) = 0$.
Differentiating $D_{\mathrm{KL}}(q_S \,\|\, q_{T_m})$ with fixed $q_{T_m}$ directly yields $-g_m^{\mathrm{shape}}$.
Finally, since $d_m - d_B = (z_{T_m} - z_S) - (z_B - z_S) = s_m$, linearity gives $h_m^{\mathrm{shape}} = \operatorname{embed}_{\mathcal{K}}\!\big(q \odot (s_m - \bar{s}_m)\big)$ with $\bar{s}_m = \mathbb{E}_{v\sim q}[s_m(v)]$.
Evaluating the $F^+$-inner product over $v \in \mathcal{K}$ substitutes $p_S(v) = m_{\mathcal{K}} q(v)$:
\[
  \langle h_m^{\mathrm{shape}},\, g_m^{\mathrm{shape}} \rangle_{F^+}
  = \sum_{v \in \mathcal{K}} \frac{q(v)^2\,(s_m(v)-\bar{s}_m)(d_m(v)-\bar{d}_m)}{m_{\mathcal{K}}\,q(v)}
  = \frac{1}{m_{\mathcal{K}}}\,\langle s_m, d_m \rangle_{q}.
\]
Applying the same identity to $\|h_m^{\mathrm{shape}}\|_{F^+} = m_{\mathcal{K}}^{-1/2}\|s_m\|_q$ and $\|g_m^{\mathrm{shape}}\|_{F^+} = m_{\mathcal{K}}^{-1/2}\|d_m\|_q$ cancels $m_{\mathcal{K}}^{-1}$ and establishes Eq.~\eqref{eq:fisher-equivalence}.
\end{proof}

Thus, at each intermediate depth, the student's own candidate probabilities determine how strongly each token contributes to the comparison.
The score is invariant to a constant added to either shift across $\mathcal{K}_t^{(\ell)}$, including offsets from full-vocabulary log normalization.

\section{Experimental Setup and Evaluation Protocols}
\label{app:experiment-details}

\subsection{Student Backbones and Domain Specialists}
\label{app:experiment-models}

Table~\ref{tab:experiment-models} lists the initial student checkpoints (which also serve as the shared base reference $B$ during routing) and the three RL domain specialists $\{T_m\}_{m=1}^3$ across all three model scales.
Within each scale, the student and all three specialists share an identical transformer architecture, hidden dimension, decoder depth $L$, and vocabulary mapping, enabling parameter-free intermediate readouts through each model's own native final RMSNorm and language-modeling head.

\begin{table}[t]
    \caption{\textbf{Initial students and domain-specialized RL teachers across the three evaluated scales.}
        Repository names link directly to their public Hugging Face releases.}
    \label{tab:experiment-models}
    \centering
    \small
    \setlength{\tabcolsep}{6pt}
    \renewcommand{\arraystretch}{1.15}
    \begin{tabular}{@{}llcl@{}}
        \toprule
        Scale & Role & Depth $L$ & Public Checkpoint (Hugging Face Repository) \\
        \midrule
        \multirow{4}{*}{\textbf{1.5B}}
        & Initial Student / Base ($B$) & 28 & \hfmodel{deepseek-ai/DeepSeek-R1-Distill-Qwen-1.5B}{deepseek-ai/DeepSeek-R1-Distill-Qwen-1.5B} \\
        & Math Specialist ($T_1$) & 28 & \hfmodel{hbx/JustRL-DeepSeek-1.5B}{hbx/JustRL-DeepSeek-1.5B} \\
        & Coding Specialist ($T_2$) & 28 & \hfmodel{agentica-org/DeepCoder-1.5B-Preview}{agentica-org/DeepCoder-1.5B-Preview} \\
        & IF Specialist ($T_3$) & 28 & \hfmodel{nvidia/Nemotron-Research-Reasoning-Qwen-1.5B}{nvidia/Nemotron-Research-Reasoning-Qwen-1.5B} (ProRL v2) \\
        \midrule
        \multirow{4}{*}{\textbf{3B}}
        & Initial Student / Base ($B$) & 36 & \hfmodel{BytedTsinghua-SIA/Open-MOPD-SmolLM3-3B-MixSFT}{BytedTsinghua-SIA/Open-MOPD-SmolLM3-3B-MixSFT} \\
        & Math Specialist ($T_1$) & 36 & \hfmodel{BytedTsinghua-SIA/Open-MOPD-SmolLM3-3B-RL-Math}{BytedTsinghua-SIA/Open-MOPD-SmolLM3-3B-RL-Math} \\
        & Coding Specialist ($T_2$) & 36 & \hfmodel{BytedTsinghua-SIA/Open-MOPD-SmolLM3-3B-RL-Code}{BytedTsinghua-SIA/Open-MOPD-SmolLM3-3B-RL-Code} \\
        & IF Specialist ($T_3$) & 36 & \hfmodel{BytedTsinghua-SIA/Open-MOPD-SmolLM3-3B-RL-IF}{BytedTsinghua-SIA/Open-MOPD-SmolLM3-3B-RL-IF} \\
        \midrule
        \multirow{4}{*}{\textbf{7B}}
        & Initial Student / Base ($B$) & 28 & \hfmodel{deepseek-ai/DeepSeek-R1-Distill-Qwen-7B}{deepseek-ai/DeepSeek-R1-Distill-Qwen-7B} \\
        & Math Specialist ($T_1$) & 28 & \hfmodel{Skywork/Skywork-OR1-Math-7B}{Skywork/Skywork-OR1-Math-7B} \\
        & Coding Specialist ($T_2$) & 28 & \hfmodel{nvidia/AceReason-Nemotron-7B}{nvidia/AceReason-Nemotron-7B} \\
        & IF Specialist ($T_3$) & 28 & \hfmodel{yolay/RAIF-DeepSeek-Qwen-7B}{yolay/RAIF-DeepSeek-Qwen-7B} \\
        \bottomrule
    \end{tabular}
\end{table}

\subsection{Training Configurations and Baseline Implementations}
\label{app:experiment-training}

\paragraph{Training Hyperparameters.}
Table~\ref{tab:training-hyperparams} summarizes the training configurations across all three backbones.
Prompts are drawn with equal domain representation ($1:1:1$) from DAPO-Math-17k~\citep{yu2025dapo}, DeepCoder-Preview-Dataset~\citep{luo2025deepcoder}, and the HIR subset of Rubrics-To-Tokens~\citep{turleingrubrics}.
For SmolLM3-3B, we retain all 49,869 balanced prompts with official domain system prompts, a 2,304-token prompt cap (preserving prompts up to 2,109 tokens without truncation), BF16 model weights, and FP32 log-probability computation.
The 3B and 7B runs use standard random shuffling over the mixed-domain prompt pool; the 1.5B run matches the sequential ordering of its dynamic-supervision control series so that single-factor ablations remain strictly comparable.
Across all scales, every rollout batch is partitioned into two optimization minibatches, and all compared methods at a given scale share the identical student initialization, teacher panel, prompt pool, rollout sampling parameters, learning-rate schedule, and update budget.

\begin{table}[t]
    \caption{\textbf{Training hyperparameters for \methodname{} across model families and scales.}
        All baselines at each scale match the corresponding prompt pool, rollout batch size, response length cap, learning rate, and update budget.}
    \label{tab:training-hyperparams}
    \centering
    \small
    \setlength{\tabcolsep}{8pt}
    \renewcommand{\arraystretch}{1.14}
    \begin{tabular}{@{}lccc@{}}
        \toprule
        Setting & R1-Distill-Qwen-1.5B & SmolLM3-3B & R1-Distill-Qwen-7B \\
        \midrule
        Training prompt pool (Math / Code / IF) & 2,400 ($800\times 3$) & 49,869 ($16{,}623\times 3$) & 2,400 ($800\times 3$) \\
        Total training updates ($N_{\mathrm{tot}}$) & 150 & 150 & 100 \\
        Rollout batch / PPO minibatch (prompts) & 16 / 8 & 128 / 64 & 128 / 64 \\
        On-policy responses per prompt & 2 & 2 & 2 \\
        Max prompt / response length (tokens) & 2,048 / 10,240 & 2,304 / 16,384 & 2,048 / 16,384 \\
        Learning rate \& schedule & \multicolumn{3}{c}{Constant at $10^{-5}$ throughout training} \\
        Precision (weights / log-prob) & BF16 / FP32 readout & BF16 / FP32 & BF16 / FP32 readout \\
        Decoder blocks $L$ / Candidate set $\mathcal{C}$ & 28 / $\{2,\dots,27\}$ & 36 / $\{2,\dots,35\}$ & 28 / $\{2,\dots,27\}$ \\
        Initial intermediate blocks $\mathcal{S}_1$ & $\{2,3,4\}$ & $\{2,3,4\}$ & $\{25,26,27\}$ \\
        Active intermediate budget $k$ / EMA $\beta$ & 3 / 0.9 & 3 / 0.9 & 3 / 0.9 \\
        Candidate support $K$ (output / intermediate) & 16 / 16 & 16 / 16 & 16 / 16 \\
        Intermediate supervision window $|\mathcal{I}|$ & Last 2,000 tokens & Last 2,000 tokens & Last 2,000 tokens \\
        Intermediate objective weight & 1.0 (mean over $\mathcal{S}_n$) & 1.0 (mean over $\mathcal{S}_n$) & 1.0 (mean over $\mathcal{S}_n$) \\
        \bottomrule
    \end{tabular}
\end{table}

\paragraph{Controlled Baseline Implementations.}
All baselines share the student's top-16 candidate support at the output layer ($\ell=L$) and the exact training budget of Table~\ref{tab:training-hyperparams}:
\begin{itemize}[leftmargin=*,noitemsep,topsep=2pt]
    \item \textbf{MOPD}~\citep{ma2026mopd} routes each prompt at the output layer to the specialist matching its source domain.
    \item \textbf{MOPD-Router}~\citep{xu2026mopd-router} applies token-level base-relative cosine routing (Eq.~\eqref{eq:final-cosine-score}) across all three specialists at the output layer.
    \item \textbf{Open-MOPD}~\citep{gao2026open-mopd} reweights domain contributions using rollout token shares and teacher--student gap magnitudes ($\alpha=1$) while refreshing student-dependent rewards across inner minibatch updates on frozen rollout candidate IDs.
    \item \textbf{Latent-MOPD}~\citep{fang2026latent-mopd} supervises the last three intermediate blocks (blocks 25--27 on Qwen and blocks 33--35 on SmolLM3-3B) across all response positions using identity-mapped representation alignment to the prompt's domain specialist, with a 10-update linear crossfade from representation supervision to output-layer token distillation under mixed-domain rollout updates.
\end{itemize}

\subsection{Benchmark Evaluation, Score Aggregation, and Diagnostic Protocols}
\label{app:evaluation-protocols}

\paragraph{Domain Benchmarks and Decoding Settings.}
We use BF16 inference for all evaluations and disable internal validation during training.
\begin{itemize}[leftmargin=*,noitemsep,topsep=2pt]
    \item \textbf{Mathematics.} We sample $n=16$ responses per problem on AIME24 and AIME25 (30 problems each)~\citep{maa2025aime} and AIMO (83 problems)~\citep{aimo2024validation}. On both Qwen backbones, we use temperature $0.7$, top-$p=0.95$, and a 31,744-token output cap.
    \item \textbf{Coding.} On both Qwen backbones, we evaluate LiveCodeBench v5~\citep{jain2024livecodebench} on the 279-problem DeepCoder split ($n=4$, temperature $0.6$, top-$p=0.95$, 32,768-token cap). Across all three scales, CodeContests evaluates 165 test problems ($n=16$, temperature $0.7$, top-$p=0.95$, 15,360-token cap), requiring candidates to pass all public, private, and generated tests within a 10\,s timeout and 1,024\,MiB memory limit. CodeElo evaluates 408 Codeforces problems across 57 contests ($n=8$, temperature $0.6$, top-$p=0.95$, 32,768-token cap) graded locally via SandboxFusion, reporting both response/problem solve rates and estimated contest Elo ratings.
    \item \textbf{Instruction Following.} On IFEval~\citep{zhou2023ifeval} (541 prompts), we average $n=16$ sampled responses at temperature $0.7$ on 1.5B and use greedy decoding ($n=1$, native chat template without a system prompt, 32,768-token cap) on 7B. On IFBench (300 prompts), both Qwen backbones use greedy decoding ($n=1$, 32,768-token cap). We score the final response after the closing reasoning tag.
\end{itemize}
For multi-sample benchmarks, $\text{Avg@}n$ denotes mean per-response accuracy and $\text{Pass@}n$ denotes the fraction of problems solved by at least one of the $n$ sampled responses.

\paragraph{SmolLM3-3B Decoding Settings.}
The base model, specialists, and students use the same native thinking chat template across all eight benchmarks.
We use the official domain system prompts for AIME24/25, LiveCodeBench v5, IFEval, and IFBench, and reuse the AIME24 system prompt for AIMO.
On AIME24, AIME25, and AIMO, we sample $n=16$ responses per problem at temperature $0.6$.
At temperature $1.0$, we sample four responses per problem on the official 167-problem LiveCodeBench v5 split and one response per prompt on IFEval and IFBench.
For these six benchmarks, we use top-$p=0.95$ and cap each response at 30,000 tokens within a 32,768-token context window.
CodeContests and CodeElo use the decoding settings described above.

\paragraph{Score Aggregation and Capability Recovery.}
Within each domain, \textbf{Math Avg.} is the equal mean of AIME24, AIME25, and AIMO Avg@16; \textbf{Coding Avg.} is the equal mean of LiveCodeBench Avg@4, CodeContests Avg@16, and CodeElo Avg@8; and \textbf{IF Avg.} is the equal mean of IFEval and IFBench, where each IF benchmark averages strict-prompt, strict-instruction, loose-prompt, and loose-instruction accuracies.
\textbf{Overall} weights the three domain averages equally: $\text{Overall} = \frac{1}{3}\sum_{d} \text{Avg}_d$.
Let $B_d$, $T_d$, and $S_d$ denote the Base, domain-specialist teacher, and distilled student scores for domain $d$ (computed at full source precision prior to table rounding).
Following standard OPD normalization~\citep{li2026rethinking-opd}, domain recovery, mean recovery, and overall recovery are defined as
\begin{equation}
  \mathrm{Rec}_d = 100\,\frac{S_d - B_d}{T_d - B_d}, \qquad
  \mathrm{Mean\ Rec.} = \frac{1}{3}\sum_{d=1}^3 \mathrm{Rec}_d, \qquad
  \mathrm{Overall\ Rec.} = 100\,\frac{\sum_{d=1}^3 (S_d - B_d)}{\sum_{d=1}^3 (T_d - B_d)}.
  \label{eq:recovery-definitions}
\end{equation}
All methods within each backbone share identical Base and specialist reference anchors.
On SmolLM3-3B and IFBench (1.5B/7B), all anchors are evaluated under the exact student protocol; on the Qwen backbones, shared reference anchors reuse archived qualification runs where 1.5B LiveCodeBench teacher generations used a 65,536-token cap and 7B LiveCodeBench/IFEval Base anchors used native templates and a 15,000-token cap, providing a common scale for all compared methods.

\paragraph{Controlled Ablation and Diagnostic Protocols.}
For controlled multi-run mechanism ablations (\S\ref{subsec:adaptive-placement-analysis}, \S\ref{subsec:intermediate-supervision-analysis}, and Appendix~\ref{app:topk-sensitivity}), models are evaluated on the core three-domain suite comprising Math Avg@16 (AIME24/25/AIMO), LiveCodeBench v5 Avg@4, and IFEval four-metric average, with Overall Rec.\ computed from these three domain scores via Eq.~\eqref{eq:recovery-definitions}.
In the preliminary depth-profile diagnostics (\S\ref{subsec:prelim-observations}, Figures~\ref{fig:overview}(a) and~\ref{fig:depth-profiles}), full-vocabulary forward KL $D_{\mathrm{KL}}(p_{T_m,t}^{(\ell)} \,\|\, p_{S,t}^{(\ell)})$ is evaluated in BF16 across all decoder blocks on fixed prompt--response prefixes (12 trajectories per domain), averaging across all response positions within each trajectory and weighting trajectories equally per domain.
In the depthwise expert fusion diagnostics (\S\ref{subsec:expert-fusion-analysis}, Figure~\ref{fig:expert-fusion}), fusion weights are read out offline across all 35 intermediate blocks and the output router (\texttt{Out}) at up to 256 evenly spaced response positions per trajectory: Figure~\ref{fig:expert-participation} tracks $N_{\mathrm{eff}}$ on checkpoint-generated rollouts across steps 0--150 (50 training prompts per domain), and Figure~\ref{fig:expert-composition} evaluates step-150 specialist weight compositions on fixed Base-generated trajectories (12 prompts per domain), averaged over active tokens ($\tilde{m}_t=1$) per prompt and then equally across prompts.

\section{Additional Analyses and Comparisons}
\label{app:additional-analyses}

\subsection{Sensitivity to Candidate Support Size \texorpdfstring{$K$}{K}}
\label{app:topk-sensitivity}

Both output-level MOPD and \methodname{} evaluate token-level objectives on the student's top-$K$ candidate set (\S\ref{subsec:overall-objective}).
To assess the sensitivity of \methodname{} to the intermediate candidate size $K$---and to test whether widening the candidate support of output-only MOPD narrows the performance gap---we vary intermediate $K \in \{8, 16, 32\}$ in \methodname{} (with output $K_{\mathrm{out}}=16$ fixed) alongside output-only MOPD with $K_{\mathrm{out}} \in \{8, 16, 32\}$ under matched 150-update training on the 1.5B backbone.

\begin{table}[t]
    \caption{\textbf{Sensitivity to candidate support size $K$ on the 1.5B backbone.}
        MOPD varies the output-layer candidate size $K_{\mathrm{out}}$; \methodname{} varies the per-layer intermediate candidate size $K$ while holding $K_{\mathrm{out}}=16$ fixed.
        Scores and recovery rates (\%) follow the controlled three-domain ablation suite (\S\ref{app:evaluation-protocols}).
        Bold marks the best result in each metric column.}
    \label{tab:topk-sensitivity}
    \centering
    \small
    \setlength{\tabcolsep}{7pt}
    \renewcommand{\arraystretch}{1.14}
    \begin{tabular}{@{}lccccccc@{}}
        \toprule
        Method & Output $K_{\mathrm{out}}$ & Interm.\ $K$ & Math & Coding & IF & Mean Rec. & Overall Rec. \\
        \midrule
        \rowcolor{LMTableGroup}\multicolumn{8}{l}{\textbf{Output-Only Distillation}} \\
        MOPD & 8 & -- & 50.68 & 22.94 & 66.73 & 89.36 & 81.58 \\
        MOPD & 16 & -- & 49.75 & 22.94 & 66.74 & 87.46 & 79.78 \\
        MOPD & 32 & -- & 52.20 & 22.31 & 66.25 & 89.37 & 82.39 \\
        \midrule
        \rowcolor{LMTableGroup}\multicolumn{8}{l}{\textbf{Dynamic Depthwise Distillation}} \\
        \methodname{} & 16 & 8 & \textbf{54.11} & 25.99 & 66.20 & 107.77 & 93.30 \\
        \rowcolor{LMTableOurs}
        \textcolor{LMTableAccent}{\textbf{\methodname{} (default)}} & 16 & 16 & 52.19 & 26.88 & \textbf{67.29} & 108.77 & \textbf{93.42} \\
        \methodname{} & 16 & 32 & 51.56 & \textbf{27.69} & 66.96 & \textbf{110.23} & 93.10 \\
        \bottomrule
    \end{tabular}
\end{table}

Table~\ref{tab:topk-sensitivity} yields two clear findings:
\begin{itemize}[leftmargin=*,noitemsep,topsep=2pt]
    \item \textbf{\methodname{} is highly robust to intermediate candidate size.}
    Across a fourfold change in intermediate support ($K \in \{8, 16, 32\}$), \methodname{} maintains an exceptionally tight Overall Recovery band of 93.10\%--93.42\%---a maximum spread of only 0.32 percentage points---with Mean Recovery consistently exceeding 107.7\%.
    Individual domains exhibit mild trade-offs across $K$ ($K=8$ attains the highest Math score at 54.11\%, $K=32$ attains the highest Coding score at 27.69\%, and $K=16$ attains the highest IF score at 67.29\%), with our default $K=16$ achieving the best Overall Recovery (93.42\%).

    \item \textbf{Widening output-only MOPD's candidate support does not close the gap.}
    Across $K_{\mathrm{out}} \in \{8, 16, 32\}$, output-only MOPD remains within 79.78\%--82.39\% Overall Recovery (peaking at 82.39\% for $K_{\mathrm{out}}=32$).
    Every tested \methodname{} configuration exceeds the strongest output-only MOPD setting by at least 10.71 percentage points in Overall Recovery (93.10\%--93.42\% vs.\ 82.39\%) and by more than 18.4 percentage points in Mean Recovery, showing that adjusting output-layer candidate truncation alone cannot match \methodname{}.
\end{itemize}

\subsection{Comparison with Published Open-MOPD Results on SmolLM3-3B}
\label{app:open-mopd-comparison}

\paragraph{Training Settings.}
Open-MOPD and \methodname{} start from the same SmolLM3-3B MixSFT checkpoint and distill the same three RL specialists on the student's top-16 candidates.
Both use DAPO-Math-17k for mathematics.
For coding and instruction following, Open-MOPD uses DeepScaler-24k and Nemotron-IF-RL-46k, respectively, while we use DeepCoder-Preview-Dataset and the HIR subset of Rubrics-To-Tokens.
\citet{gao2026open-mopd} report prompt shares of 39.8\% for Math, 39.8\% for Code, and 20.3\% for IF.
We randomly shuffle a balanced pool of 49,869 prompts, with 16,623 per domain.
Open-MOPD samples one response per prompt and trains for 600 steps at a learning rate of $1.5\times10^{-6}$, splitting each rollout batch of 1,024 prompts into four minibatches of 256~\citep[\S2.3 and Table~8]{gao2026open-mopd}.
We sample two responses per prompt and train for 150 steps at a learning rate of $10^{-5}$, splitting each rollout batch of 128 prompts into two minibatches of 64.

\begin{table}[t]
    \caption{\textbf{SmolLM3-3B results on five shared benchmarks (\%).}
        Math averages AIME24 and AIME25. Code uses LiveCodeBench v5 (167 problems). IF averages strict prompt-level accuracy on IFEval and IFBench\_test.
        We recompute the three-domain average with equal domain weights.
        The sampling budgets for AIME, LiveCodeBench, and IF are 64, 10, and 1 responses per problem in \citet{gao2026open-mopd} and 16, 4, and 1 in our evaluation.}
    \label{tab:smollm3-published-comparison}
    \centering
    \small
    \setlength{\tabcolsep}{7pt}
    \renewcommand{\arraystretch}{1.15}
    \begin{tabular}{lcccc}
    \toprule
    Model & Math & Code & IF & 3-Domain Avg. \\
    \midrule
    \rowcolor{LMTableGroup}\multicolumn{5}{l}{\textbf{Initial Student}} \\
    MixSFT~\citep{gao2026open-mopd} & 17.95 & 15.99 & 41.46 & 25.13 \\
    MixSFT (our evaluation) & 17.92 & 15.72 & 41.42 & 25.02 \\
    \midrule
    \rowcolor{LMTableGroup}\multicolumn{5}{l}{\textbf{Distilled Students}} \\
    Open-MOPD~\citep{gao2026open-mopd} & 22.42 & 20.84 & \textbf{49.58} & 30.95 \\
    \rowcolor{LMTableOurs}
    \textcolor{LMTableAccent}{\textbf{\methodname{} (ours)}} & \textbf{22.92} & \textbf{23.35} & 48.10 & \textbf{31.46} \\
    \bottomrule
    \end{tabular}
\end{table}

\paragraph{Results on Shared Benchmarks.}
Table~\ref{tab:smollm3-published-comparison} compares \methodname{} with the published Open-MOPD model on the five benchmarks common to both evaluations.
Our evaluation of the initial MixSFT checkpoint differs from the published scores by less than 0.3 percentage points in each domain.
After distillation, \methodname{} achieves a three-domain average of 31.46\%, exceeding Open-MOPD's 30.95\% by 0.51 percentage points.
The largest gain comes from LiveCodeBench v5, where \methodname{} improves on Open-MOPD by 2.51 points (23.35\% vs.\ 20.84\%), alongside a 0.50-point gain on AIME24/25 (22.92\% vs.\ 22.42\%).

\section{Complete Benchmark Results}
\label{app:full-results}

Tables~\ref{tab:full-results-7b}, \ref{tab:full-results-1p5b}, and~\ref{tab:full-results-3b} report per-benchmark accuracy, pass rates ($\text{Pass@}n$), CodeElo ratings, and per-column capability recovery for all methods in Table~\ref{tab:main-results} across the three evaluated backbones.

\begin{table*}[htbp]
    \caption{\textbf{Complete benchmark results on DeepSeek-R1-Distill-Qwen-7B.}
        All values except CodeElo rating (Elo) are percentages.
        Each distilled method reports benchmark scores followed by per-column capability recovery; bold marks the highest Mean and Overall recovery, and shading highlights \methodname{}.}
    \label{tab:full-results-7b}
    \centering
    \begingroup
    \setlength{\tabcolsep}{4pt}
    \renewcommand{\arraystretch}{1.12}
    \resizebox{\textwidth}{!}{%
    \begin{tabular}{l*{20}{c}}
    \toprule
    \multirow{3}{*}{Method}
    & \multicolumn{7}{c}{Math}
    & \multicolumn{8}{c}{Coding}
    & \multicolumn{3}{c}{Instruction Following}
    & \multicolumn{2}{c}{Recovery} \\
    \cmidrule(lr){2-8}\cmidrule(lr){9-16}\cmidrule(lr){17-19}\cmidrule(lr){20-21}
    & \multicolumn{2}{c}{AIME24} & \multicolumn{2}{c}{AIME25}
    & \multicolumn{2}{c}{AIMO} & \multirow{2}{*}{Avg.}
    & \multicolumn{2}{c}{LiveCodeBench} & \multicolumn{2}{c}{CodeContests}
    & \multicolumn{3}{c}{CodeElo} & \multirow{2}{*}{Avg.}
    & IFEval & IFBench & \multirow{2}{*}{Avg.}
    & \multirow{2}{*}{Mean} & \multirow{2}{*}{Overall} \\
    \cmidrule(lr){2-3}\cmidrule(lr){4-5}\cmidrule(lr){6-7}
    \cmidrule(lr){9-10}\cmidrule(lr){11-12}\cmidrule(lr){13-15}
    \cmidrule(lr){17-17}\cmidrule(lr){18-18}
    & Avg & Pass & Avg & Pass & Avg & Pass &
    & Avg & Pass & Avg & Pass & Avg & Pass & Elo &
    & Avg & Avg & & & \\
    \midrule
    \rowcolor{LMTableGroup}\multicolumn{21}{l}{\texttt{DeepSeek-R1-Distill-Qwen-7B}} \\
    Base & 54.58 & 86.67 & 39.38 & 70.00 & 83.13 & 96.39 & 59.03 & 36.38 & 49.46 & 18.07 & 39.39 & 18.38 & 36.03 & 1359.77 & 24.28 & 62.46 & 17.20 & 39.83 & & \\
    Teachers & 68.54 & 86.67 & 55.42 & 83.33 & 88.93 & 95.18 & 70.96 & 47.22 & 59.14 & 23.11 & 46.06 & 27.97 & 50.98 & 1845.72 & 32.77 & 71.38 & 19.08 & 45.23 & & \\
    \midrule
    MOPD & 64.38 & 83.33 & 51.46 & 76.67 & 88.33 & 95.18 & 68.05 & 47.04 & 59.50 & 22.54 & 44.24 & 26.16 & 46.08 & 1689.00 & 31.92 & 67.10 & 19.58 & 43.34 & -- & -- \\
    \lmrecovery{recovery rate} & \lmrecovery{70.16\%} & \lmrecovery{--} & \lmrecovery{75.30\%} & \lmrecovery{50.01\%} & \lmrecovery{89.63\%} & \lmrecovery{--} & \lmrecovery{75.62\%} & \lmrecovery{98.35\%} & \lmrecovery{103.70\%} & \lmrecovery{88.72\%} & \lmrecovery{72.73\%} & \lmrecovery{81.15\%} & \lmrecovery{67.21\%} & \lmrecovery{67.75\%} & \lmrecovery{89.97\%} & \lmrecovery{51.97\%} & \lmrecovery{126.48\%} & \lmrecovery{64.95\%} & \lmrecovery{76.85\%} & \lmrecovery{78.11\%} \\
    MOPD-Router & 64.79 & 86.67 & 48.54 & 73.33 & 89.08 & 96.39 & 67.47 & 47.58 & 60.93 & 23.71 & 46.06 & 26.04 & 46.81 & 1755.46 & 32.44 & 66.14 & 20.96 & 43.55 & -- & -- \\
    \lmrecovery{recovery rate} & \lmrecovery{73.15\%} & \lmrecovery{--} & \lmrecovery{57.12\%} & \lmrecovery{25.01\%} & \lmrecovery{102.61\%} & \lmrecovery{--} & \lmrecovery{70.74\%} & \lmrecovery{103.31\%} & \lmrecovery{118.51\%} & \lmrecovery{112.03\%} & \lmrecovery{100.00\%} & \lmrecovery{79.87\%} & \lmrecovery{72.13\%} & \lmrecovery{81.43\%} & \lmrecovery{96.21\%} & \lmrecovery{41.18\%} & \lmrecovery{200.10\%} & \lmrecovery{68.85\%} & \lmrecovery{78.60\%} & \lmrecovery{78.72\%} \\
    Open-MOPD & 63.12 & 90.00 & 47.92 & 70.00 & 86.14 & 95.18 & 65.73 & 44.35 & 55.20 & 22.27 & 43.03 & 23.74 & 43.14 & 1608.04 & 30.12 & 69.79 & 21.03 & 45.41 & -- & -- \\
    \lmrecovery{recovery rate} & \lmrecovery{61.21\%} & \lmrecovery{--} & \lmrecovery{53.22\%} & \lmrecovery{0.00\%} & \lmrecovery{51.98\%} & \lmrecovery{--} & \lmrecovery{56.14\%} & \lmrecovery{73.55\%} & \lmrecovery{59.27\%} & \lmrecovery{83.46\%} & \lmrecovery{54.55\%} & \lmrecovery{55.91\%} & \lmrecovery{47.54\%} & \lmrecovery{51.09\%} & \lmrecovery{68.87\%} & \lmrecovery{82.15\%} & \lmrecovery{203.40\%} & \lmrecovery{103.26\%} & \lmrecovery{76.09\%} & \lmrecovery{70.18\%} \\
    Latent-MOPD & 66.67 & 83.33 & 51.67 & 76.67 & 88.40 & 97.59 & 68.91 & 49.01 & 60.57 & 23.03 & 41.82 & 27.14 & 50.98 & 1830.74 & 33.06 & 66.45 & 21.67 & 44.06 & -- & -- \\
    \lmrecovery{recovery rate} & \lmrecovery{86.58\%} & \lmrecovery{--} & \lmrecovery{76.60\%} & \lmrecovery{50.01\%} & \lmrecovery{90.92\%} & \lmrecovery{--} & \lmrecovery{82.81\%} & \lmrecovery{116.53\%} & \lmrecovery{114.81\%} & \lmrecovery{98.50\%} & \lmrecovery{36.36\%} & \lmrecovery{91.37\%} & \lmrecovery{100.00\%} & \lmrecovery{96.92\%} & \lmrecovery{103.49\%} & \lmrecovery{44.68\%} & \lmrecovery{237.71\%} & \lmrecovery{78.29\%} & \lmrecovery{88.20\%} & \lmrecovery{88.67\%} \\
    \rowcolor{LMTableOurs}
    \textcolor{LMTableAccent}{\textbf{\methodname{}}} & 64.58 & 83.33 & 50.62 & 73.33 & 88.10 & 97.59 & 67.77 & 48.30 & 59.50 & 24.20 & 44.85 & 26.72 & 46.57 & 1735.91 & 33.07 & 68.93 & 22.07 & 45.50 & -- & -- \\
    \rowcolor{LMTableOurs}
    \lmrecovery{recovery rate} & \lmrecovery{71.66\%} & \lmrecovery{--} & \lmrecovery{70.11\%} & \lmrecovery{25.01\%} & \lmrecovery{85.73\%} & \lmrecovery{--} & \lmrecovery{73.24\%} & \lmrecovery{109.92\%} & \lmrecovery{103.70\%} & \lmrecovery{121.80\%} & \lmrecovery{81.82\%} & \lmrecovery{86.90\%} & \lmrecovery{70.49\%} & \lmrecovery{77.40\%} & \lmrecovery{103.60\%} & \lmrecovery{72.46\%} & \lmrecovery{259.20\%} & \lmrecovery{104.98\%} & \lmrecovery{\textbf{93.94\%}} & \lmrecovery{\textbf{89.86\%}} \\
    \bottomrule
    \end{tabular}%
    }
    \endgroup
\end{table*}

\begin{table*}[htbp]
    \caption{\textbf{Complete benchmark results on DeepSeek-R1-Distill-Qwen-1.5B.}
        All values except CodeElo rating (Elo) are percentages.
        Each distilled method reports benchmark scores followed by per-column capability recovery; bold marks the highest Mean and Overall recovery, and shading highlights \methodname{}.}
    \label{tab:full-results-1p5b}
    \centering
    \begingroup
    \setlength{\tabcolsep}{4pt}
    \renewcommand{\arraystretch}{1.12}
    \resizebox{\textwidth}{!}{%
    \begin{tabular}{l*{20}{c}}
    \toprule
    \multirow{3}{*}{Method}
    & \multicolumn{7}{c}{Math}
    & \multicolumn{8}{c}{Coding}
    & \multicolumn{3}{c}{Instruction Following}
    & \multicolumn{2}{c}{Recovery} \\
    \cmidrule(lr){2-8}\cmidrule(lr){9-16}\cmidrule(lr){17-19}\cmidrule(lr){20-21}
    & \multicolumn{2}{c}{AIME24} & \multicolumn{2}{c}{AIME25}
    & \multicolumn{2}{c}{AIMO} & \multirow{2}{*}{Avg.}
    & \multicolumn{2}{c}{LiveCodeBench} & \multicolumn{2}{c}{CodeContests}
    & \multicolumn{3}{c}{CodeElo} & \multirow{2}{*}{Avg.}
    & IFEval & IFBench & \multirow{2}{*}{Avg.}
    & \multirow{2}{*}{Mean} & \multirow{2}{*}{Overall} \\
    \cmidrule(lr){2-3}\cmidrule(lr){4-5}\cmidrule(lr){6-7}
    \cmidrule(lr){9-10}\cmidrule(lr){11-12}\cmidrule(lr){13-15}
    \cmidrule(lr){17-17}\cmidrule(lr){18-18}
    & Avg & Pass & Avg & Pass & Avg & Pass &
    & Avg & Pass & Avg & Pass & Avg & Pass & Elo &
    & Avg & Avg & & & \\
    \midrule
    \rowcolor{LMTableGroup}\multicolumn{21}{l}{\texttt{DeepSeek-R1-Distill-Qwen-1.5B}} \\
    Base & 30.62 & 70.00 & 21.04 & 33.33 & 63.33 & 89.16 & 38.33 & 12.90 & 22.22 & 5.15 & 21.82 & 5.45 & 14.71 & 618.23 & 7.83 & 47.67 & 11.76 & 29.71 & & \\
    Teachers & 48.96 & 76.67 & 34.79 & 56.67 & 80.05 & 93.98 & 54.60 & 21.33 & 30.82 & 10.11 & 23.03 & 9.38 & 22.06 & 943.00 & 13.61 & 73.78 & 23.93 & 48.85 & & \\
    \midrule
    MOPD & 43.54 & 73.33 & 30.62 & 50.00 & 75.08 & 93.98 & 49.75 & 22.94 & 33.69 & 10.19 & 27.88 & 9.38 & 22.30 & 946.82 & 14.17 & 66.74 & 20.84 & 43.79 & -- & -- \\
    \lmrecovery{recovery rate} & \lmrecovery{70.46\%} & \lmrecovery{49.97\%} & \lmrecovery{69.71\%} & \lmrecovery{71.42\%} & \lmrecovery{70.25\%} & \lmrecovery{99.91\%} & \lmrecovery{70.18\%} & \lmrecovery{119.15\%} & \lmrecovery{133.39\%} & \lmrecovery{101.60\%} & \lmrecovery{500.73\%} & \lmrecovery{99.87\%} & \lmrecovery{103.32\%} & \lmrecovery{101.18\%} & \lmrecovery{109.75\%} & \lmrecovery{73.05\%} & \lmrecovery{74.62\%} & \lmrecovery{73.54\%} & \lmrecovery{84.49\%} & \lmrecovery{77.29\%} \\
    MOPD-Router & 42.50 & 76.67 & 30.62 & 46.67 & 74.92 & 90.36 & 49.35 & 26.34 & 36.20 & 12.31 & 27.88 & 12.01 & 25.00 & 1059.18 & 16.89 & 64.75 & 18.11 & 41.43 & -- & -- \\
    \lmrecovery{recovery rate} & \lmrecovery{64.78\%} & \lmrecovery{99.95\%} & \lmrecovery{69.71\%} & \lmrecovery{57.14\%} & \lmrecovery{69.35\%} & \lmrecovery{24.93\%} & \lmrecovery{67.73\%} & \lmrecovery{159.57\%} & \lmrecovery{162.57\%} & \lmrecovery{144.37\%} & \lmrecovery{500.73\%} & \lmrecovery{166.92\%} & \lmrecovery{140.00\%} & \lmrecovery{135.77\%} & \lmrecovery{156.88\%} & \lmrecovery{65.41\%} & \lmrecovery{52.22\%} & \lmrecovery{61.22\%} & \lmrecovery{95.28\%} & \lmrecovery{77.20\%} \\
    Open-MOPD & 44.58 & 76.67 & 27.92 & 46.67 & 74.25 & 90.36 & 48.92 & 20.16 & 27.96 & 9.77 & 27.27 & 9.19 & 19.36 & 838.25 & 13.04 & 68.15 & 18.36 & 43.26 & -- & -- \\
    \lmrecovery{recovery rate} & \lmrecovery{76.14\%} & \lmrecovery{99.95\%} & \lmrecovery{50.01\%} & \lmrecovery{57.14\%} & \lmrecovery{65.29\%} & \lmrecovery{24.93\%} & \lmrecovery{65.07\%} & \lmrecovery{86.17\%} & \lmrecovery{66.71\%} & \lmrecovery{93.20\%} & \lmrecovery{450.64\%} & \lmrecovery{95.20\%} & \lmrecovery{63.30\%} & \lmrecovery{67.75\%} & \lmrecovery{90.23\%} & \lmrecovery{78.43\%} & \lmrecovery{54.28\%} & \lmrecovery{70.76\%} & \lmrecovery{75.35\%} & \lmrecovery{71.24\%} \\
    Latent-MOPD & 48.33 & 80.00 & 31.46 & 50.00 & 77.48 & 95.18 & 52.43 & 22.49 & 31.54 & 10.61 & 26.06 & 10.08 & 21.81 & 962.91 & 14.39 & 67.66 & 19.64 & 43.65 & -- & -- \\
    \lmrecovery{recovery rate} & \lmrecovery{96.58\%} & \lmrecovery{149.93\%} & \lmrecovery{75.77\%} & \lmrecovery{71.42\%} & \lmrecovery{84.66\%} & \lmrecovery{124.91\%} & \lmrecovery{86.64\%} & \lmrecovery{113.83\%} & \lmrecovery{108.39\%} & \lmrecovery{110.00\%} & \lmrecovery{350.46\%} & \lmrecovery{117.80\%} & \lmrecovery{96.65\%} & \lmrecovery{106.13\%} & \lmrecovery{113.63\%} & \lmrecovery{76.58\%} & \lmrecovery{64.78\%} & \lmrecovery{72.83\%} & \lmrecovery{91.03\%} & \lmrecovery{84.00\%} \\
    \rowcolor{LMTableOurs}
    \textcolor{LMTableAccent}{\textbf{\methodname{}}} & 46.25 & 76.67 & 31.25 & 53.33 & 79.07 & 92.77 & 52.19 & 26.88 & 36.20 & 13.56 & 29.09 & 12.65 & 26.23 & 1142.40 & 17.70 & 67.29 & 20.29 & 43.79 & -- & -- \\
    \rowcolor{LMTableOurs}
    \lmrecovery{recovery rate} & \lmrecovery{85.22\%} & \lmrecovery{99.95\%} & \lmrecovery{74.25\%} & \lmrecovery{85.70\%} & \lmrecovery{94.12\%} & \lmrecovery{74.92\%} & \lmrecovery{85.19\%} & \lmrecovery{165.96\%} & \lmrecovery{162.57\%} & \lmrecovery{169.57\%} & \lmrecovery{600.90\%} & \lmrecovery{183.29\%} & \lmrecovery{156.67\%} & \lmrecovery{161.40\%} & \lmrecovery{170.93\%} & \lmrecovery{75.16\%} & \lmrecovery{70.09\%} & \lmrecovery{73.54\%} & \lmrecovery{\textbf{109.89\%}} & \lmrecovery{\textbf{91.79\%}} \\
    \bottomrule
    \end{tabular}%
    }
    \endgroup
\end{table*}

\begin{table*}[htbp]
    \caption{\textbf{Complete benchmark results on \texttt{SmolLM3-3B} after 150 updates.}
        All values except the estimated CodeElo rating (Elo) are percentages.
        Math reports Avg@16 and Pass@16; LiveCodeBench v5 (167 problems), CodeContests, and CodeElo report Avg@4/Pass@4, Avg@16/Pass@16, and Avg@8/Pass@8, respectively.
        IFEval and IFBench each average the four strict/loose prompt/instruction accuracies.
        Each distilled model reports benchmark scores in its first row and per-column recovery $100(S-B)/(T-B)$ in its second row.
        Dashes in Pass columns indicate unavailable per-problem verdicts or recoveries with missing anchors or a non-positive $T-B$ gap.
        Mean and Overall recovery follow Eq.~\eqref{eq:recovery-definitions}; bold marks the best aggregate recovery.}
    \label{tab:full-results-3b}
    \centering
    \begingroup
    \setlength{\tabcolsep}{4pt}
    \renewcommand{\arraystretch}{1.12}
    \resizebox{\textwidth}{!}{%
    \begin{tabular}{l*{20}{c}}
    \toprule
    \multirow{3}{*}{Method}
    & \multicolumn{7}{c}{Math}
    & \multicolumn{8}{c}{Coding}
    & \multicolumn{3}{c}{Instruction Following}
    & \multicolumn{2}{c}{Recovery} \\
    \cmidrule(lr){2-8}\cmidrule(lr){9-16}\cmidrule(lr){17-19}\cmidrule(lr){20-21}
    & \multicolumn{2}{c}{AIME24} & \multicolumn{2}{c}{AIME25}
    & \multicolumn{2}{c}{AIMO} & \multirow{2}{*}{Avg.}
    & \multicolumn{2}{c}{LiveCodeBench} & \multicolumn{2}{c}{CodeContests}
    & \multicolumn{3}{c}{CodeElo} & \multirow{2}{*}{Avg.}
    & IFEval & IFBench & \multirow{2}{*}{Avg.}
    & \multirow{2}{*}{Mean} & \multirow{2}{*}{Overall} \\
    \cmidrule(lr){2-3}\cmidrule(lr){4-5}\cmidrule(lr){6-7}
    \cmidrule(lr){9-10}\cmidrule(lr){11-12}\cmidrule(lr){13-15}
    \cmidrule(lr){17-17}\cmidrule(lr){18-18}
    & Avg & Pass & Avg & Pass & Avg & Pass &
    & Avg & Pass & Avg & Pass & Avg & Pass & Elo &
    & Avg & Avg & & & \\
    \midrule
    \rowcolor{LMTableGroup}\multicolumn{21}{l}{\texttt{SmolLM3-3B}} \\
    Base & 15.21 & -- & 20.62 & -- & 51.13 & 85.54 & 28.99 & 15.72 & -- & 2.61 & 12.12 & 2.88 & 11.76 & 665.84 & 7.07 & 70.83 & 22.19 & 46.51 &  &  \\
    Teachers & 24.38 & -- & 24.17 & -- & 61.45 & 87.95 & 36.66 & 21.86 & -- & 14.58 & 35.76 & 8.49 & 24.75 & 1242.74 & 14.98 & 80.59 & 27.31 & 53.95 &  &  \\
    \midrule
    MOPD & 23.75 & -- & 25.00 & -- & 60.77 & 89.16 & 36.51 & 21.71 & -- & 10.00 & 26.67 & 6.83 & 20.34 & 1029.96 & 12.85 & 78.26 & 25.36 & 51.81 & -- & -- \\
    \lmrecovery{recovery rate} & \lmrecovery{93.18\%} & \lmrecovery{--} & \lmrecovery{123.53\%} & \lmrecovery{--} & \lmrecovery{93.43\%} & \lmrecovery{150.00\%} & \lmrecovery{97.96\%} & \lmrecovery{97.56\%} & \lmrecovery{--} & \lmrecovery{61.71\%} & \lmrecovery{61.54\%} & \lmrecovery{70.49\%} & \lmrecovery{66.04\%} & \lmrecovery{63.12\%} & \lmrecovery{73.06\%} & \lmrecovery{76.06\%} & \lmrecovery{61.99\%} & \lmrecovery{71.22\%} & \lmrecovery{80.75\%} & \lmrecovery{80.77\%} \\
    MOPD-Router & 24.79 & -- & 22.71 & -- & 61.45 & 84.34 & 36.32 & 21.11 & -- & 12.84 & 32.73 & 9.56 & 25.00 & 1165.47 & 14.50 & 76.82 & 24.79 & 50.81 & -- & -- \\
    \lmrecovery{recovery rate} & \lmrecovery{104.55\%} & \lmrecovery{--} & \lmrecovery{58.82\%} & \lmrecovery{--} & \lmrecovery{100.00\%} & \lmrecovery{-50.00\%} & \lmrecovery{95.48\%} & \lmrecovery{87.80\%} & \lmrecovery{--} & \lmrecovery{85.44\%} & \lmrecovery{87.18\%} & \lmrecovery{119.13\%} & \lmrecovery{101.89\%} & \lmrecovery{86.61\%} & \lmrecovery{94.02\%} & \lmrecovery{61.38\%} & \lmrecovery{50.83\%} & \lmrecovery{57.76\%} & \lmrecovery{82.42\%} & \lmrecovery{82.78\%} \\
    Open-MOPD & 25.21 & 60.00 & 24.38 & 40.00 & 60.39 & 85.54 & 36.66 & 22.75 & 37.72 & 9.13 & 29.09 & 5.67 & 18.63 & 938.40 & 12.52 & 78.56 & 26.16 & 52.36 & -- & -- \\
    \lmrecovery{recovery rate} & \lmrecovery{109.09\%} & \lmrecovery{--} & \lmrecovery{105.88\%} & \lmrecovery{--} & \lmrecovery{89.78\%} & \lmrecovery{0.00\%} & \lmrecovery{99.95\%} & \lmrecovery{114.63\%} & \lmrecovery{--} & \lmrecovery{54.43\%} & \lmrecovery{71.79\%} & \lmrecovery{49.73\%} & \lmrecovery{52.83\%} & \lmrecovery{47.25\%} & \lmrecovery{68.90\%} & \lmrecovery{79.16\%} & \lmrecovery{77.65\%} & \lmrecovery{78.64\%} & \lmrecovery{82.49\%} & \lmrecovery{82.40\%} \\
    Latent-MOPD & 22.29 & 46.67 & 26.25 & 46.67 & 59.41 & 89.16 & 35.98 & 24.10 & 35.93 & 15.30 & 36.36 & 13.85 & 29.17 & 1350.96 & 17.75 & 78.56 & 25.99 & 52.27 & -- & -- \\
    \lmrecovery{recovery rate} & \lmrecovery{77.27\%} & \lmrecovery{--} & \lmrecovery{158.82\%} & \lmrecovery{--} & \lmrecovery{80.29\%} & \lmrecovery{150.00\%} & \lmrecovery{91.17\%} & \lmrecovery{136.59\%} & \lmrecovery{--} & \lmrecovery{106.01\%} & \lmrecovery{102.56\%} & \lmrecovery{195.63\%} & \lmrecovery{133.96\%} & \lmrecovery{118.76\%} & \lmrecovery{135.11\%} & \lmrecovery{79.13\%} & \lmrecovery{74.19\%} & \lmrecovery{77.43\%} & \lmrecovery{\textbf{101.24\%}} & \lmrecovery{\textbf{101.82\%}} \\
    \rowcolor{LMTableOurs}
    \textcolor{LMTableAccent}{\textbf{\methodname{}}} & 23.12 & 50.00 & 22.71 & 46.67 & 59.71 & 84.34 & 35.18 & 23.35 & 34.73 & 13.41 & 33.33 & 11.15 & 28.43 & 1389.39 & 15.97 & 77.71 & 26.07 & 51.89 & -- & -- \\
    \rowcolor{LMTableOurs}
    \lmrecovery{recovery rate} & \lmrecovery{86.36\%} & \lmrecovery{--} & \lmrecovery{58.82\%} & \lmrecovery{--} & \lmrecovery{83.21\%} & \lmrecovery{-50.00\%} & \lmrecovery{80.72\%} & \lmrecovery{124.39\%} & \lmrecovery{--} & \lmrecovery{90.19\%} & \lmrecovery{89.74\%} & \lmrecovery{147.54\%} & \lmrecovery{128.30\%} & \lmrecovery{125.42\%} & \lmrecovery{112.60\%} & \lmrecovery{70.46\%} & \lmrecovery{75.81\%} & \lmrecovery{72.30\%} & \lmrecovery{88.54\%} & \lmrecovery{88.94\%} \\
    \bottomrule
    \end{tabular}%
    }
    \endgroup
\end{table*}

\end{document}